\documentclass{article}

\PassOptionsToPackage{numbers, compress}{natbib}

\usepackage[dblblindworkshop,final]{neurips_2026}
\workshoptitle{Foundation Models for the Brain and Body}

\usepackage[utf8]{inputenc} %
\usepackage[T1]{fontenc} %
\usepackage[hidelinks]{hyperref} %
\hypersetup{pdftitle={Scaling fMRI Foundation Models with Native-Space Data from Heterogeneous Public Studies}, pdfauthor={Xujin Chris Liu, Connor Lane, Hassan Muhammad, Tanishq Abraham, Paul Scotti}}
\usepackage{url} %
\usepackage{booktabs} %
\usepackage{amsfonts} %
\usepackage{nicefrac} %
\usepackage{microtype} %
\usepackage{xcolor} %
\usepackage{colortbl} %
\usepackage{graphicx} %
\usepackage{subcaption} %
\usepackage{float} %
\usepackage{flafter} %
\graphicspath{{figures/}}


\title{Scaling fMRI Foundation Models with Native-Space Data from Heterogeneous Public Studies}

\author{%
  Xujin ``Chris'' Liu\thanks{Work done during a summer 2026 internship at Sophont. Correspondence to: \texttt{paul@sophontai.com}}\\
  Sophont, NYU\\
    \And
  Connor Lane\\
  Sophont
  \And
    Hassan Muhammad\\
  Sophont
  \And
  Tanishq Abraham\\
  Sophont
  \And
  Paul Scotti\\
  Sophont
}

\begin{document}

{\setlength{\tabcolsep}{3pt}\maketitle}
\setcounter{footnote}{0} %

\begin{abstract}
  Preparing fMRI for foundation model training usually involves computationally expensive data cleaning and alignment steps, including nonlinear deformation of brains to a shared anatomical template. We test a minimalist approach that preserves brains' native shape and greatly 
simplifies the preprocessing pipeline, placing more burden on the foundation model. 
Our pipeline prepares the median participant's data in less than $16$ minutes
on one CPU core, enabling us to train the first fMRI foundation model on most of OpenNeuro's eligible data: 
$22{,}373$ recording hours from $837$ studies and approximately $30{,}000$ participants. We evaluate the resulting model on 
seven classification tasks from the Brainmarks benchmark suite.
We hypothesized that native-space pretraining would trail template-space pretraining at matched data scale and that scaling to more data would close the gap. Surprisingly, the two perform roughly on par, and at a fixed training budget, more data gives modest gains.
Our work is an initial step toward large-scale native-space pretraining.
We release our code, training-ready data shards, and pretrained weights.
Code and data: \href{https://github.com/SophontAI/native-fmri-pretraining}{github.com/SophontAI/native-fmri-pretraining}. Weights: \href{https://huggingface.co/medarc/native-fmri-pretraining}{huggingface.co/medarc/native-fmri-pretraining}.

\end{abstract}

\begin{figure}[H]
  \centering
  \includegraphics{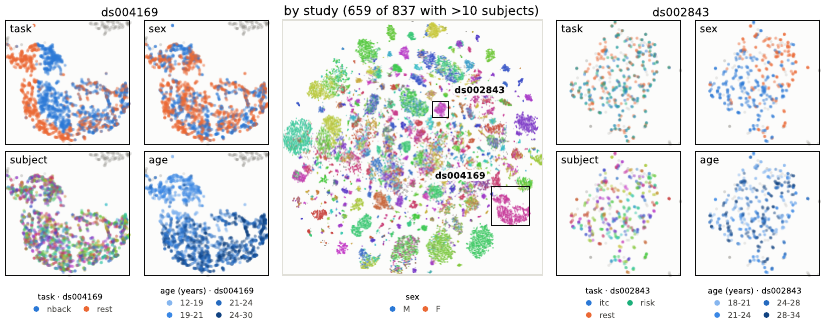}
  \caption{
    \textbf{$t$-SNE projection of fMRI foundation model embeddings on OpenNeuro.}
    Each point is the time-averaged embedding of one participant's runs of one task within one study ($70{,}943$ points).
    (middle) Points colored by study (\texttt{ds} accession IDs).
    (left/right) Single-study insets colored by task, sex, subject ID, and age.
    }\label{fig:atlas}
\end{figure}

\section{Introduction}\label{sec:intro}

Functional MRI (fMRI) measures human brain activity noninvasively, and everyone's brain has its
unique features. Traditional fMRI analyses preprocess extensively to clean and normalize the data to
template spaces, then apply classical statistics to detect hypothesized patterns
\cite{poldrack2011handbook}. A newer strategy is to train a large neural network on a large amount of
fMRI data and let it \emph{learn} whatever patterns are present. Self-supervised learning makes this
possible without manual labels. The catch for these fMRI ``foundation models'' is
scale: relative to the million hours of internet video behind a recent video foundation model
\cite{assran2025v}, their pretraining corpora remain small
\cite{caro2024brainlm,dong2024brainjepa,wang2025neurostorm,wang2026omnifmri,lane2025cortexmae}. To
build \emph{true} foundation models for fMRI, we need to scale up.

We start by reducing a key bottleneck to scaling: data preprocessing. Despite promising to replace
preprocessing-heavy analysis pipelines, fMRI foundation models still train on data that has
undergone hours of preprocessing per subject \cite{esteban2019fmriprep,glasser2013minimal}, much of it
surface reconstruction and the nonlinear registration that normalizes different brains onto a
common template \cite{fischl2012freesurfer,avants2009advanced}. We remove those steps and train directly in each subject's native anatomical space, preserving individual shape. What remains is T1w bias correction and segmentation, head-motion correction, rigid (rotation and translation only) BOLD-to-T1w and T1w-to-template registration, one spatial resampling, and per-voxel z-scoring and resampling to $1$~s (Section~\ref{sec:methods}). Preprocessing then takes under $16$~min for the median participant on one CPU core.

This lets us train on OpenNeuro \cite{markiewicz2021openneuro}, an archive of over a
thousand independently contributed studies; our training corpus has about $30{,}000$ participants across $837$ studies
(Figure~\ref{fig:atlas}; Appendix~\ref{sec:corpus-details}).\footnote{Participant IDs are unique only within a study, so this count may slightly overcount unique participants.} Most previous fMRI foundation models were
trained on a handful of large, protocol-harmonized cohorts such as HCP-YA \cite{vanessen2013hcp},
UK Biobank \cite{miller2016multimodal}, and ABCD \cite{casey2018adolescent}, and native-space pretraining has so far been shown on three clinical cohorts \cite{wang2026flexibrain}. We test whether this broader collection supports effective pretraining.

We pretrain 4D vision transformers (ViTs) \cite{dosovitskiy2020vit} with a masked autoencoder (MAE)
objective \cite{he2021mae} on HCP-YA and on subsets of OpenNeuro, and evaluate them on Brainmarks classification tasks \cite{lane2025cortexmae}. We find that
native-space pretraining scores slightly lower than or similar to MNI-space pretraining on the same participants, and that the full OpenNeuro model outscores the MNI-space model on three of the seven targets and comes within a point on three more, even when evaluated in MNI space. At a fixed training budget, scaling OpenNeuro from about $1.5$K to $22$K hours gives modest gains. We release our code, training-ready OpenNeuro data, and pretrained weights. 

\begin{figure}[!h]
  \centering
  \includegraphics[width=\textwidth]{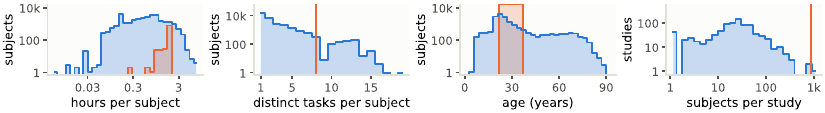}
  \caption{
    \textbf{Dataset characteristics of OpenNeuro (blue) and HCP-YA (orange).}
    Count axes are logarithmic. Blue shows OpenNeuro training records by hours ($29{,}740$), training and validation subject IDs by task count ($30{,}656$) and by recorded age ($54\%$ of IDs), and studies by subject count ($837$).
    Orange shows hours for our $880$ HCP-YA participants; orange lines and the band mark its fixed task protocol, age range, and single study.
    }\label{fig:corpus-row}
\end{figure}

\section{Methods}\label{sec:methods}

\paragraph{Model and pretraining.}
Our model is an MAE \cite{he2021mae} applied to 4D fMRI volume time series. Following CortexMAE \cite{lane2025cortexmae}, we zero out voxels outside cortical grey matter, then tokenize the 4D data into cuboid patches, keeping only patches in which more than $10\%$ of voxels are cortical grey matter.
Importantly, we use subject-specific cortical grey-matter masks computed with SynthSeg \cite{billot2023synthseg}, whereas CortexMAE used a fixed template-space cortex mask.
We use volumes rather than the flat maps of CortexMAE's flagship model: flat maps require surface reconstruction and a nonlinear mapping of each surface onto a shared sphere, and we remove both steps. Our conclusions therefore concern volumetric models of cortical grey matter.
Patches span $6{\times}6{\times}6$ voxels ($12$~mm per side) and four frames ($4$~s after resampling to $1$~s).
One training sample is a
$16$~s clip from one BOLD run, and we apply tube masking. We draw $96$ patch positions (cells) uniformly at random as context and $32$ of the remaining cells as reconstruction targets; each cell spans the full clip.
A ViT-L encoder \cite{dosovitskiy2020vit} encodes the context patches using
rotary embeddings \cite{su2021roformer}.
A cross-attending decoder predicts the target cells' voxel time courses following CrossMAE
\cite{fu2024crossmae}. Every pretraining run, on the six OpenNeuro subsets and two HCP-YA preparations below, uses the same budget of $200{,}000$ AdamW \cite{loshchilov2019adamw} updates with batch size $128$ on one H100 GPU (Appendix~\ref{sec:training-details}), so smaller corpora are revisited more often: about $155$ passes over the $747$~h subset and $5$ over the full corpus.

\paragraph{Pretraining corpora.}
HCP-YA \cite{vanessen2013hcp} is a single-site study of
healthy young adults on one $3$T scanner under one protocol: per participant, four resting-state
runs and seven task paradigms \cite{barch2013function}. We use the $880$ participants of the
Brainmarks \cite{lane2025cortexmae} training batches, disjoint from the Task21 validation and test participants, for $15{,}383$ runs and $1{,}482$ recording hours. 

OpenNeuro studies use the Brain Imaging Data Structure (BIDS) format \cite{gorgolewski2016bids} and vary in acquisition, cohort, and task composition
(Figure~\ref{fig:corpus-row}).
As of July 2026, we sampled participants with a whole-brain T1w image and at least one BOLD run of $50$ or more frames, capping each participant at $20$ runs and dropping runs that cover under $60\%$ of the brain; we apply no motion-based exclusion (Appendix~\ref{sec:corpus-details}). This yields $29{,}678$ distinct
within-study subject IDs, $837$ studies, $172{,}614$ runs, and $22{,}373$ recording hours,
plus $980$ separate validation subjects. We measure data scale in recording hours, the total BOLD recording time. Randomly subsampling the full shard list gives six cumulative subsets of $747$, $1{,}520$, $2{,}984$, $5{,}919$, $11{,}837$, and $22{,}373$~h.
The numbers of studies, runs, and task names grow with subset size (Appendix Table~\ref{tab:scaling-subsets}), so these experiments measure their combined effect.

\paragraph{Data preparation.}
We use two data preparations: MNI template space and native space.
For MNI space, we use the official MNI-preprocessed HCP-YA data \cite{glasser2013minimal}; we do not prepare OpenNeuro in MNI space, since a standard template-based pipeline \cite{esteban2019fmriprep} is costly at large scale. 

For native space, we prepare both HCP-YA and OpenNeuro with our own minimal pipeline (Appendix~\ref{sec:prep-rationale} explains why each step is kept). We bias-correct each T1w image \cite{tustison2010n4} and segment it with SynthSeg
\cite{billot2023synthseg}. We use SynthMorph \cite{hoffmann2024synthmorph,fu2025synthmorphrigid} to compute
rigid T1w-to-MNI152NLin2009cAsym \cite{fonov2011unbiased} and mean-BOLD-to-T1w transforms.
We compose these with the per-volume motion-correction transforms and resample each BOLD series once
onto a standard $2$~mm grid.
We z-score each voxel time series within its run and resample it from its acquired repetition time (TR) to $1$~s (Appendix~\ref{sec:temporal}).
On one CPU core, preparation costs about $340$~s per subject plus $50$~s per BOLD run and $0.3$~s per acquired frame: under $16$~min for the median training record and close to an hour at our $20$-run cap (Appendix~\ref{sec:training-details}).

The rigid MNI alignment preserves each subject's anatomy while standardizing orientation and position on a shared $2$~mm grid, so the space is anatomically native but not scanner-native.

\paragraph{Benchmarks.}
We evaluate the frozen pretrained encoders on seven probe classification tasks using Brainmarks \cite{lane2025cortexmae}.
We include two state-decoding tasks: 
$21$-way HCP-YA task condition classification
\cite{vanessen2013hcp} and $24$-way NSD COCO category classification
\cite{allen2022nsd};
two demographic tasks: AABC age bin and sex classification \cite{aabc2025release1,bookheimer2019hcpaging,harms2018lifespan,vanessen2017balsa};
and three clinical diagnosis tasks: PPMI Parkinson's disease vs.\ prodromal \cite{marek2011ppmi}, ABIDE autism vs.\ control \cite{dimartino2014abide}, and ADHD vs.\ control \cite{adhd200consortium2012}.
The OpenNeuro training corpus contains no benchmark data.
Our main analyses use each benchmark's own MNI-normalized data with the Brainmarks evaluation protocol (Appendix~\ref{sec:training-details}). Our native-space models therefore face an additional hurdle: they must generalize from native-space pretraining to fully preprocessed, MNI-normalized benchmark scans.
Appendix~\ref{sec:downstream-sensitivity} reports performance on native-space versions of the same benchmarks. We report mean $\pm$ s.d.\ across pretraining seeds: three for the full OpenNeuro corpus and each HCP-YA preparation, and two for each smaller OpenNeuro subset.

\section{Results}\label{sec:results}
Table~\ref{tab:arc} shows how downstream classification changes when we simplify preprocessing (rows 1 and 2), replace a single-cohort pretraining set with data from hundreds of studies (rows 2 and 3), and increase pretraining data (rows 3 and 4). Main evaluations use MNI-normalized scans for every model, including those pretrained on native-space data; Appendix Table~\ref{tab:benchmark-full} repeats them for our models on native-space scans.

\paragraph{Native-space and template-space pretraining perform similarly on HCP-YA.}
We hold the HCP-YA participants, architecture, and schedule fixed and change only how the pretraining
data was prepared (rows 1 and 2). Row 1 (MNI) matches or exceeds row 2 (native) on all seven tasks, by at most $1.5$ percentage points (ABIDE: $58.8\%$ vs.\ $57.3\%$). This ordering depends on evaluation preprocessing: on native-space Task21 scans, the native-pretrained model instead outperforms its MNI-pretrained counterpart ($94.4\%$ vs.\ $93.3\%$; Appendix Figure~\ref{fig:space-grid}). 

\begin{table}[!htb]
\centering
\scriptsize
\setlength{\tabcolsep}{4pt}
\renewcommand{\arraystretch}{1.12}
\begin{tabular}{@{}r l l r cc cc ccc@{}}
\toprule
& & & & \multicolumn{2}{c}{State dec.} & \multicolumn{2}{c}{\shortstack{Demographics (AABC)}} & \multicolumn{3}{c}{Clinical status} \\
\cmidrule(lr){5-6}\cmidrule(lr){7-8}\cmidrule(lr){9-11}
\# & Corpus & Prep. & Hours & Task21 & NSD & Age & Sex & PPMI & ABIDE & ADHD-200 \\
\midrule
1 & HCP-YA & MNI & 1,482 & \textbf{95.6}{\tiny$\pm$0.2} & 25.0{\tiny$\pm$1.0} & 55.5{\tiny$\pm$0.3} & \textbf{86.9}{\tiny$\pm$0.2} & 56.6{\tiny$\pm$1.2} & \textbf{58.8}{\tiny$\pm$1.6} & \textbf{58.6}{\tiny$\pm$0.6} \\
2 & HCP-YA & native & 1,482 & 94.8{\tiny$\pm$0.3} & 25.0{\tiny$\pm$1.0} & 55.2{\tiny$\pm$0.3} & 86.5{\tiny$\pm$0.9} & 56.6{\tiny$\pm$1.2} & 57.3{\tiny$\pm$1.7} & 57.8{\tiny$\pm$0.6} \\
3 & OpenNeuro & native & 1,520 & 95.0{\tiny$\pm$0.2} & \textbf{26.6}{\tiny$\pm$0.2} & 54.1{\tiny$\pm$0.3} & 85.8{\tiny$\pm$0.3} & 57.7{\tiny$\pm$0.4} & 57.0{\tiny$\pm$1.4} & 58.5{\tiny$\pm$0.6} \\
4 & OpenNeuro & native & 22,373 & 95.4{\tiny$\pm$0.3} & \textbf{26.6}{\tiny$\pm$0.7} & \textbf{57.2}{\tiny$\pm$0.7} & 86.5{\tiny$\pm$0.5} & \textbf{57.9}{\tiny$\pm$0.8} & 57.5{\tiny$\pm$0.2} & 58.0{\tiny$\pm$0.5} \\
\midrule
\multicolumn{11}{@{}l}{\emph{Published models}} \\[1pt]
\textcolor{black!55}{5} & \textcolor{black!55}{Omni-fMRI~\cite{wang2026omnifmri}} & \textcolor{black!55}{n.r.} & \textcolor{black!55}{n.r.} & \textcolor{black!55}{85.1} & \textcolor{black!55}{12.9} & \textcolor{black!55}{52.5} & \textcolor{black!55}{86.5} & \textcolor{black!55}{56.9} & \textcolor{black!55}{54.0} & \textcolor{black!55}{60.2} \\
\textcolor{black!55}{6} & \textcolor{black!55}{NeuroSTORM~\cite{wang2025neurostorm}} & \textcolor{black!55}{MNI} & \textcolor{black!55}{$>$9K} & \textcolor{black!55}{70.5} & \textcolor{black!55}{12.2} & \textcolor{black!55}{56.6} & \textcolor{black!55}{82.7} & \textcolor{black!55}{53.4} & \textcolor{black!55}{53.5} & \textcolor{black!55}{61.1} \\
\textcolor{black!55}{7} & \textcolor{black!55}{CortexMAE-V~\cite{lane2025cortexmae}} & \textcolor{black!55}{MNI} & \textcolor{black!55}{2,058} & \textcolor{black!55}{96.2{\tiny$\pm$0.3}} & \textcolor{black!55}{27.7{\tiny$\pm$0.7}} & \textcolor{black!55}{53.4{\tiny$\pm$0.5}} & \textcolor{black!55}{86.3{\tiny$\pm$0.7}} & \textcolor{black!55}{59.1{\tiny$\pm$1.2}} & \textcolor{black!55}{60.4{\tiny$\pm$0.8}} & \textcolor{black!55}{58.8{\tiny$\pm$1.1}} \\
\bottomrule
\end{tabular}
\vspace{0.5em}
\caption{
    \textbf{Downstream probe classification comparison.}
    Rows 1--4 use our CortexMAE adaptation and differ only in pretraining data.
    Rows 5--7 were rerun by us with the official Brainmarks code \cite{lane2025cortexmae} on the same benchmarks and protocol; their Prep.\ and Hours come from each paper (n.r.: not reported; Appendix~\ref{sec:training-details}).
    All models are evaluated on MNI-normalized scans. Scores are means $\pm$ s.d.\ across pretraining runs ($8$ for CortexMAE-V); rows 5 and 6 are single checkpoints.
    State decoding uses accuracy; other tasks use balanced accuracy. Bold marks the best of rows 1--4 in each column.
    }
\label{tab:arc}
\end{table}

\paragraph{OpenNeuro pretraining improves image decoding but lowers age and sex accuracy at similar recording hours.}
Using the same native-space pipeline, we compare pretraining on $1{,}482$ hours from $880$ HCP-YA participants (row 2) with $1{,}520$ hours from about $2{,}000$ participants in $604$ OpenNeuro studies (row 3). Row 3 is lower than row 2 on age ($54.1\%$ vs.\ $55.2\%$) and sex ($85.8\%$ vs.\ $86.5\%$) but higher on NSD ($26.6\%$ vs.\ $25.0\%$), PPMI ($57.7\%$ vs.\ $56.6\%$), and ADHD-200 ($58.5\%$ vs.\ $57.8\%$). Heterogeneous public data supports effective pretraining, but the same amount of recording time does not yield the same benefit for every task.

\begin{figure}[!htb]
  \centering
  \includegraphics[width=\textwidth]{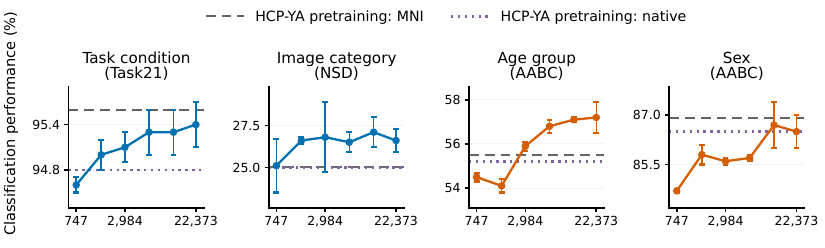}
  \caption{\textbf{Adding OpenNeuro pretraining data improves some tasks more than others.}
    Each model pretrains for $200{,}000$ updates on native-space OpenNeuro fMRI; the horizontal axis shows recording hours (log scale). All evaluations use MNI-normalized scans. Points and bars show mean $\pm$ s.d.\ across pretraining runs: accuracy for Task21 and NSD, balanced accuracy for age and sex. Dashed (MNI) and dotted (native) lines show means of models pretrained on $1{,}482$~h of HCP-YA, near the second OpenNeuro point ($1{,}520$~h). More analyses are in Appendix Figure~\ref{fig:scaling-effects}.}\label{fig:scaling-main}
\end{figure}

\paragraph{More OpenNeuro data helps age and sex most, with smaller gains elsewhere.}
Increasing OpenNeuro pretraining from $747$ to $22{,}373$ recording hours (row 4) raises age balanced accuracy from $54.5\%$ to $57.2\%$ and sex from $84.7\%$ to $86.5\%$ (Figure~\ref{fig:scaling-main}; Appendix Table~\ref{tab:benchmark-full}). Compared with row 1 (MNI-preprocessed HCP-YA), row 4 is higher on age ($57.2\%$ vs.\ $55.5\%$), NSD ($26.6\%$ vs.\ $25.0\%$), and PPMI ($57.9\%$ vs.\ $56.6\%$) but lower on ABIDE ($57.5\%$ vs.\ $58.8\%$). Task21, sex, and ADHD-200 remain within one point.

At a fixed budget, several tasks gain little at the largest corpus sizes. Task21, age, and sex show the clearest positive slopes (Appendix Figure~\ref{fig:scaling-effects}). These gains also depend on evaluation preprocessing: the age slope falls from $0.66$ to $0.01$ points per doubling of pretraining hours when evaluation scans remain in native space (Appendix~\ref{sec:downstream-sensitivity}).

\paragraph{The full OpenNeuro model is competitive with published checkpoints.}
Rows 5--7 of Table~\ref{tab:arc} are Omni-fMRI \cite{wang2026omnifmri}, NeuroSTORM \cite{wang2025neurostorm}, and the volumetric CortexMAE-V \cite{lane2025cortexmae}. Our final model (row 4) has the highest age score of rows 4--7 ($57.2\%$ vs.\ $52.5$--$56.6\%$) and ties Omni-fMRI on sex, while leading it and NeuroSTORM by more than $10$ points on both state-decoding targets. It trails CortexMAE-V (row 7) on Task21, NSD, PPMI, and ABIDE, and scores lowest on ADHD-200. These models also differ in architecture, training, and input preparation, so they do not isolate the effect of pretraining data.

\section{Conclusion}\label{sec:discussion}
To our knowledge, ours is the first fMRI foundation model pretrained on most of OpenNeuro. The closest prior work, Thomas et al.\ \cite{thomas2022selfsupervised}, pretrained sequence models on $34$ OpenNeuro datasets and $1{,}726$ individuals; our corpus spans $837$ studies and nearly $30{,}000$ participants, about seventeen times as many, and is the first OpenNeuro pretraining corpus prepared without nonlinear template normalization.

Our full model is pretrained only on native-space data, yet on MNI-normalized benchmark scans it outperforms the MNI-pretrained HCP-YA model on age, NSD, and PPMI, and is competitive on Task21, sex, and ADHD-200. Our pipeline prepares the median participant in under $16$ minutes on one CPU core, which makes hundreds of public studies practical to pretrain on and lets the model learn from each participant's own anatomy rather than a template-warped version of it. We release our dataset preparation and model code (\href{https://github.com/SophontAI/native-fmri-pretraining}{github.com/SophontAI/native-fmri-pretraining}), training-ready shards (access instructions in the repository), and pretrained encoder weights (\href{https://huggingface.co/medarc/native-fmri-pretraining}{huggingface.co/medarc/native-fmri-pretraining}) so others can build on this corpus.

Each of our models trained on one GPU for a fixed budget, and held-out loss was still falling at the end of every OpenNeuro run (Appendix~\ref{sec:convergence}). Larger models, longer training, and better objectives \cite{hoffmann2022compute,sutton2019bitter} can now draw on this corpus.

\begin{ack}
This work was funded by Sophont. C.~Lane, H.~Muhammad, T.~Abraham and P.~Scotti are employees of Sophont. We thank the participants and the teams behind HCP, AABC, PPMI, NSD, ABIDE~I, ADHD-200 and OpenNeuro; each provider's requested acknowledgment is in Appendix~\ref{sec:data-ack}.
\end{ack}

\label{endofmain}

{\small
\bibliographystyle{unsrtnat}
\bibliography{references,references_additions}

\begin{thebibliography}{45}
\providecommand{\natexlab}[1]{#1}
\providecommand{\url}[1]{\texttt{#1}}
\expandafter\ifx\csname urlstyle\endcsname\relax
  \providecommand{\doi}[1]{doi: #1}\else
  \providecommand{\doi}{doi: \begingroup \urlstyle{rm}\Url}\fi

\bibitem[Poldrack et~al.(2011)Poldrack, Mumford, and
  Nichols]{poldrack2011handbook}
Russell~A. Poldrack, Jeanette~A. Mumford, and Thomas~E. Nichols.
\newblock \emph{Handbook of functional MRI data analysis}.
\newblock Cambridge University Press, Cambridge, 2011.

\bibitem[Assran et~al.(2025)Assran, Bardes, Fan, Garrido, Howes, Komeili,
  Muckley, Rizvi, Roberts, Sinha, Zholus, Arnaud, Gejji, Martin, Hogan, Dugas,
  Bojanowski, Khalidov, Labatut, Massa, Szafraniec, Krishnakumar, Li, Ma,
  Chandar, Meier, LeCun, Rabbat, and Ballas]{assran2025v}
Mido Assran, Adrien Bardes, David Fan, Quentin Garrido, Russell Howes, Mojtaba
  Komeili, Matthew Muckley, Ammar Rizvi, Claire Roberts, Koustuv Sinha, Artem
  Zholus, Sergio Arnaud, Abha Gejji, Ada Martin, Francois~Robert Hogan, Daniel
  Dugas, Piotr Bojanowski, Vasil Khalidov, Patrick Labatut, Francisco Massa,
  Marc Szafraniec, Kapil Krishnakumar, Yong Li, Xiaodong Ma, Sarath Chandar,
  Franziska Meier, Yann LeCun, Michael Rabbat, and Nicolas Ballas.
\newblock {V-JEPA} 2: Self-supervised video models enable understanding,
  prediction and planning.
\newblock \emph{arXiv preprint arXiv:2506.09985}, 2025.

\bibitem[Ortega~Caro et~al.(2024)Ortega~Caro, de~Oliveira~Fonseca, Rizvi,
  Rosati, Averill, Cross, Mittal, Zappala, Dhodapkar, Abdallah, and van
  Dijk]{caro2024brainlm}
Josue Ortega~Caro, Antonio~Henrique de~Oliveira~Fonseca, Syed Rizvi, Matteo
  Rosati, Christopher Averill, James Cross, Prateek Mittal, Emanuele Zappala,
  Rahul Dhodapkar, Chadi Abdallah, and David van Dijk.
\newblock {BrainLM}: A foundation model for brain activity recordings.
\newblock In \emph{International Conference on Learning Representations
  (ICLR)}, 2024.
\newblock URL
  \url{https://proceedings.iclr.cc/paper_files/paper/2024/hash/029ce70401321de3808b3ac39e1ab167-Abstract-Conference.html}.

\bibitem[Dong et~al.(2024)Dong, Li, Wu, Nguyen, Chong, Ji, Tong, Chen, and
  Zhou]{dong2024brainjepa}
Zijian Dong, Ruilin Li, Yilei Wu, Thuan~Tinh Nguyen, Joanna Su~Xian Chong, Fang
  Ji, Nathanael Ren~Jie Tong, Christopher Li~Hsian Chen, and Juan~Helen Zhou.
\newblock {Brain-JEPA}: Brain dynamics foundation model with gradient
  positioning and spatiotemporal masking.
\newblock In \emph{Advances in Neural Information Processing Systems
  (NeurIPS)}, volume~37, pages 86048--86073, 2024.
\newblock URL \url{https://arxiv.org/abs/2409.19407}.

\bibitem[Wang et~al.(2026{\natexlab{a}})Wang, Jiang, Peng, Li, Bang, Zhao, Fu,
  Lv, Sepulcre, Yang, He, Liu, Kong, Li, Barron, Qiu, Hirschtick, Kim, Han, Li,
  and Yuan]{wang2025neurostorm}
Cheng Wang, Yu~Jiang, Zhihao Peng, Chenxin Li, Chang-Bae Bang, Lin Zhao, Wanyi
  Fu, Jinglei Lv, Jorge Sepulcre, Carl Yang, Lifang He, Tianming Liu, Xue-Jun
  Kong, Quanzheng Li, Daniel~S. Barron, Anqi Qiu, Randy Hirschtick, Byung-Hoon
  Kim, Hongbin Han, Xiang Li, and Yixuan Yuan.
\newblock Towards a general-purpose foundation model for functional {MRI}
  analysis.
\newblock \emph{Nature Biomedical Engineering}, 2026{\natexlab{a}}.
\newblock \doi{10.1038/s41551-026-01666-y}.
\newblock URL \url{https://www.nature.com/articles/s41551-026-01666-y}.

\bibitem[Wang et~al.(2026{\natexlab{b}})Wang, Ye, Xia, Zhang, Pan, Xu, Deng,
  Wen, and Liu]{wang2026omnifmri}
Mo~Wang, Wenhao Ye, Junfeng Xia, Junxiang Zhang, Xuanye Pan, Minghao Xu,
  Haotian Deng, Hongkai Wen, and Quanying Liu.
\newblock {Omni-fMRI}: A universal atlas-free {fMRI} foundation model.
\newblock In \emph{International Conference on Machine Learning (ICML)}, volume
  306, pages 131826--131845, 2026{\natexlab{b}}.
\newblock URL \url{https://arxiv.org/abs/2601.23090}.

\bibitem[Lane et~al.(2026)Lane, Tripathy, Murali, Grandhi, Sim Zi~Yang, Gijsen,
  Das, Ram, Singh, Torrico~Villanueva, Wei, Beddow, Cort{\'e}s, Cho, Kaplan,
  Warner, Abraham, and Scotti]{lane2025cortexmae}
Connor Lane, Mihir Tripathy, Leema~Krishna Murali, Ratna~Sagari Grandhi, Shamus
  Sim Zi~Yang, Sam Gijsen, Debojyoti Das, Manish Ram, Utkarsh~Kumar Singh,
  Cesar~Kadir Torrico~Villanueva, Yuxiang Wei, Will Beddow, Gianfranco
  Cort{\'e}s, Suin Cho, Daniel~Z. Kaplan, Benjamin Warner, Tanishq~Mathew
  Abraham, and Paul~S. Scotti.
\newblock Scaling vision transformers for functional {MRI} with flat maps.
\newblock In \emph{International Conference on Machine Learning (ICML)}, volume
  306, pages 62560--62582, 2026.
\newblock URL \url{https://arxiv.org/abs/2510.13768}.

\bibitem[Esteban et~al.(2019)Esteban, Markiewicz, Blair, Moodie, Isik,
  Erramuzpe, Kent, Goncalves, DuPre, Snyder, Oya, Ghosh, Wright, Durnez,
  Poldrack, and Gorgolewski]{esteban2019fmriprep}
Oscar Esteban, Christopher~J. Markiewicz, Ross~W. Blair, Craig~A. Moodie,
  A.~Ilkay Isik, Asier Erramuzpe, James~D. Kent, Mathias Goncalves, Elizabeth
  DuPre, Madeleine Snyder, Hiroyuki Oya, Satrajit~S. Ghosh, Jessey Wright, Joke
  Durnez, Russell~A. Poldrack, and Krzysztof~J. Gorgolewski.
\newblock {fMRIPrep}: a robust preprocessing pipeline for functional {MRI}.
\newblock \emph{Nature Methods}, 16:\penalty0 111--116, 2019.
\newblock \doi{10.1038/s41592-018-0235-4}.

\bibitem[Glasser et~al.(2013)Glasser, Sotiropoulos, Wilson, Coalson, Fischl,
  Andersson, Xu, Jbabdi, Webster, Polimeni, Van~Essen, Jenkinson, and {{WU-Minn
  HCP Consortium}}]{glasser2013minimal}
Matthew~F. Glasser, Stamatios~N. Sotiropoulos, J.~Anthony Wilson, Timothy~S.
  Coalson, Bruce Fischl, Jesper~L. Andersson, Junqian Xu, Saad Jbabdi, Matthew
  Webster, Jonathan~R. Polimeni, David~C. Van~Essen, Mark Jenkinson, and
  {{WU-Minn HCP Consortium}}.
\newblock The minimal preprocessing pipelines for the {Human Connectome
  Project}.
\newblock \emph{NeuroImage}, 80:\penalty0 105--124, 2013.
\newblock \doi{10.1016/j.neuroimage.2013.04.127}.
\newblock URL \url{https://pubmed.ncbi.nlm.nih.gov/23668970/}.

\bibitem[Fischl(2012)]{fischl2012freesurfer}
Bruce Fischl.
\newblock {FreeSurfer}.
\newblock \emph{NeuroImage}, 62\penalty0 (2):\penalty0 774--781, 2012.
\newblock \doi{10.1016/j.neuroimage.2012.01.021}.

\bibitem[Avants et~al.(2009)Avants, Tustison, and Song]{avants2009advanced}
Brian~B. Avants, Nicholas~J. Tustison, and Gang Song.
\newblock {Advanced Normalization Tools} ({ANTS}).
\newblock \emph{The Insight Journal}, 2009.
\newblock \doi{10.54294/uvnhin}.
\newblock URL \url{https://hdl.handle.net/10380/3113}.

\bibitem[Markiewicz et~al.(2021)Markiewicz, Gorgolewski, Feingold, Blair,
  Halchenko, Miller, Hardcastle, Wexler, Esteban, Goncalves, Jwa, and
  Poldrack]{markiewicz2021openneuro}
Christopher~J. Markiewicz, Krzysztof~J. Gorgolewski, Franklin Feingold, Ross
  Blair, Yaroslav~O. Halchenko, Eric Miller, Nell Hardcastle, Joe Wexler, Oscar
  Esteban, Mathias Goncalves, Anita Jwa, and Russell Poldrack.
\newblock The {OpenNeuro} resource for sharing of neuroscience data.
\newblock \emph{eLife}, 10:\penalty0 e71774, 2021.
\newblock \doi{10.7554/eLife.71774}.

\bibitem[Van~Essen et~al.(2013)Van~Essen, Smith, Barch, Behrens, Yacoub, and
  Ugurbil]{vanessen2013hcp}
David~C. Van~Essen, Stephen~M. Smith, Deanna~M. Barch, Timothy E.~J. Behrens,
  Essa Yacoub, and Kamil Ugurbil.
\newblock The {WU-Minn} {Human Connectome Project}: An overview.
\newblock \emph{NeuroImage}, 80:\penalty0 62--79, 2013.
\newblock \doi{10.1016/j.neuroimage.2013.05.041}.

\bibitem[Miller et~al.(2016)Miller, Alfaro-Almagro, Bangerter, Thomas, Yacoub,
  Xu, Bartsch, Jbabdi, Sotiropoulos, Andersson, Griffanti, Douaud, Okell,
  Weale, Dragonu, Garratt, Hudson, Collins, Jenkinson, Matthews, and
  Smith]{miller2016multimodal}
Karla~L. Miller, Fidel Alfaro-Almagro, Neal~K. Bangerter, David~L. Thomas, Essa
  Yacoub, Junqian Xu, Andreas~J. Bartsch, Saad Jbabdi, Stamatios~N.
  Sotiropoulos, Jesper L.~R. Andersson, Ludovica Griffanti, Gwena{\"e}lle
  Douaud, Thomas~W. Okell, Peter Weale, Iulius Dragonu, Steve Garratt, Sarah
  Hudson, Rory Collins, Mark Jenkinson, Paul~M. Matthews, and Stephen~M. Smith.
\newblock Multimodal population brain imaging in the {UK Biobank} prospective
  epidemiological study.
\newblock \emph{Nature Neuroscience}, 19\penalty0 (11):\penalty0 1523--1536,
  2016.
\newblock \doi{10.1038/nn.4393}.

\bibitem[Casey et~al.(2018)Casey, Cannonier, Conley, Cohen, Barch, Heitzeg,
  Soules, Teslovich, Dellarco, Garavan, Orr, Wager, Banich, Speer, Sutherland,
  Riedel, Dick, Bjork, Thomas, Chaarani, Mejia, Hagler, Cornejo, Sicat, Harms,
  Dosenbach, Rosenberg, Earl, Bartsch, Watts, Polimeni, Kuperman, Fair, Dale,
  and {ABCD Imaging Acquisition Workgroup}]{casey2018adolescent}
B.~J. Casey, Tariq Cannonier, May~I. Conley, Alexandra~O. Cohen, Deanna~M.
  Barch, Mary~M. Heitzeg, Mary~E. Soules, Theresa Teslovich, Danielle~V.
  Dellarco, Hugh Garavan, Catherine~A. Orr, Tor~D. Wager, Marie~T. Banich,
  Nicole~K. Speer, Matthew~T. Sutherland, Michael~C. Riedel, Anthony~S. Dick,
  James~M. Bjork, Kathleen~M. Thomas, Bader Chaarani, Margie~H. Mejia,
  Donald~J. Hagler, Jr., M.~Daniela Cornejo, Chelsea~S. Sicat, Michael~P.
  Harms, Nico U.~F. Dosenbach, Monica Rosenberg, Eric Earl, Hauke Bartsch,
  Richard Watts, Jonathan~R. Polimeni, Joshua~M. Kuperman, Damien~A. Fair,
  Anders~M. Dale, and {ABCD Imaging Acquisition Workgroup}.
\newblock The {Adolescent Brain Cognitive Development} ({ABCD}) study: Imaging
  acquisition across 21 sites.
\newblock \emph{Developmental Cognitive Neuroscience}, 32:\penalty0 43--54,
  2018.
\newblock \doi{10.1016/j.dcn.2018.03.001}.

\bibitem[Wang et~al.(2026{\natexlab{c}})Wang, Ye, Xia, Xu, Wen, and
  Liu]{wang2026flexibrain}
Mo~Wang, Wenhao Ye, Junfeng Xia, Minghao Xu, Hongkai Wen, and Quanying Liu.
\newblock {FlexiBrain}: Resolution-agnostic voxel-level encoding for native
  {fMRI}.
\newblock In \emph{European Conference on Computer Vision (ECCV)},
  2026{\natexlab{c}}.
\newblock URL \url{https://arxiv.org/abs/2606.11500}.

\bibitem[Dosovitskiy et~al.(2021)Dosovitskiy, Beyer, Kolesnikov, Weissenborn,
  Zhai, Unterthiner, Dehghani, Minderer, Heigold, Gelly, Uszkoreit, and
  Houlsby]{dosovitskiy2020vit}
Alexey Dosovitskiy, Lucas Beyer, Alexander Kolesnikov, Dirk Weissenborn,
  Xiaohua Zhai, Thomas Unterthiner, Mostafa Dehghani, Matthias Minderer, Georg
  Heigold, Sylvain Gelly, Jakob Uszkoreit, and Neil Houlsby.
\newblock An image is worth 16x16 words: Transformers for image recognition at
  scale.
\newblock In \emph{International Conference on Learning Representations
  (ICLR)}, 2021.
\newblock URL \url{https://arxiv.org/abs/2010.11929}.

\bibitem[He et~al.(2022)He, Chen, Xie, Li, Doll{\'a}r, and Girshick]{he2021mae}
Kaiming He, Xinlei Chen, Saining Xie, Yanghao Li, Piotr Doll{\'a}r, and Ross
  Girshick.
\newblock Masked autoencoders are scalable vision learners.
\newblock In \emph{IEEE/CVF Conference on Computer Vision and Pattern
  Recognition (CVPR)}, pages 15979--15988, 2022.
\newblock \doi{10.1109/CVPR52688.2022.01553}.
\newblock URL \url{https://arxiv.org/abs/2111.06377}.

\bibitem[Billot et~al.(2023)Billot, Greve, Puonti, Thielscher, Van~Leemput,
  Fischl, Dalca, and Iglesias]{billot2023synthseg}
Benjamin Billot, Douglas~N. Greve, Oula Puonti, Axel Thielscher, Koen
  Van~Leemput, Bruce Fischl, Adrian~V. Dalca, and Juan~Eugenio Iglesias.
\newblock {SynthSeg}: Segmentation of brain {MRI} scans of any contrast and
  resolution without retraining.
\newblock \emph{Medical Image Analysis}, 86:\penalty0 102789, 2023.
\newblock \doi{10.1016/j.media.2023.102789}.
\newblock URL \url{https://arxiv.org/abs/2107.09559}.

\bibitem[Su et~al.(2024)Su, Ahmed, Lu, Pan, Bo, and Liu]{su2021roformer}
Jianlin Su, Murtadha Ahmed, Yu~Lu, Shengfeng Pan, Wen Bo, and Yunfeng Liu.
\newblock {RoFormer}: Enhanced transformer with {Rotary Position Embedding}.
\newblock \emph{Neurocomputing}, 568:\penalty0 127063, 2024.
\newblock \doi{10.1016/j.neucom.2023.127063}.
\newblock URL \url{https://arxiv.org/abs/2104.09864}.

\bibitem[Fu et~al.(2025{\natexlab{a}})Fu, Lian, Wang, Shi, Wang, Yala, Darrell,
  Efros, and Goldberg]{fu2024crossmae}
Letian Fu, Long Lian, Renhao Wang, Baifeng Shi, Xudong Wang, Adam Yala, Trevor
  Darrell, Alexei~A. Efros, and Ken Goldberg.
\newblock Rethinking patch dependence for masked autoencoders.
\newblock \emph{Transactions on Machine Learning Research}, 2025{\natexlab{a}}.
\newblock URL \url{https://arxiv.org/abs/2401.14391}.

\bibitem[Loshchilov and Hutter(2019)]{loshchilov2019adamw}
Ilya Loshchilov and Frank Hutter.
\newblock Decoupled weight decay regularization.
\newblock In \emph{International Conference on Learning Representations
  (ICLR)}, 2019.
\newblock URL \url{https://openreview.net/forum?id=Bkg6RiCqY7}.

\bibitem[Barch et~al.(2013)Barch, Burgess, Harms, Petersen, Schlaggar,
  Corbetta, Glasser, Curtiss, Dixit, Feldt, Nolan, Bryant, Hartley, Footer,
  Bjork, Poldrack, Smith, Johansen-Berg, Snyder, Van~Essen, and {{WU-Minn HCP
  Consortium}}]{barch2013function}
Deanna~M. Barch, Gregory~C. Burgess, Michael~P. Harms, Steven~E. Petersen,
  Bradley~L. Schlaggar, Maurizio Corbetta, Matthew~F. Glasser, Sandra Curtiss,
  Sachin Dixit, Cindy Feldt, Dan Nolan, Edward Bryant, Tucker Hartley, Owen
  Footer, James~M. Bjork, Russ Poldrack, Steve Smith, Heidi Johansen-Berg,
  Abraham~Z. Snyder, David~C. Van~Essen, and {{WU-Minn HCP Consortium}}.
\newblock Function in the human connectome: {Task-fMRI} and individual
  differences in behavior.
\newblock \emph{NeuroImage}, 80:\penalty0 169--189, 2013.
\newblock \doi{10.1016/j.neuroimage.2013.05.033}.

\bibitem[Gorgolewski et~al.(2016)Gorgolewski, Auer, Calhoun, Craddock, Das,
  Duff, Flandin, Ghosh, Glatard, Halchenko, Handwerker, Hanke, Keator, Li,
  Michael, Maumet, Nichols, Nichols, Pellman, Poline, Rokem, Schaefer, Sochat,
  Triplett, Turner, Varoquaux, and Poldrack]{gorgolewski2016bids}
Krzysztof~J. Gorgolewski, Tibor Auer, Vince~D. Calhoun, R.~Cameron Craddock,
  Samir Das, Eugene~P. Duff, Guillaume Flandin, Satrajit~S. Ghosh, Tristan
  Glatard, Yaroslav~O. Halchenko, Daniel~A. Handwerker, Michael Hanke, David
  Keator, Xiangrui Li, Zachary Michael, Camille Maumet, B.~Nolan Nichols,
  Thomas~E. Nichols, John Pellman, Jean-Baptiste Poline, Ariel Rokem, Gunnar
  Schaefer, Vanessa Sochat, William Triplett, Jessica~A. Turner, Ga{\"e}l
  Varoquaux, and Russell~A. Poldrack.
\newblock The brain imaging data structure, a format for organizing and
  describing outputs of neuroimaging experiments.
\newblock \emph{Scientific Data}, 3:\penalty0 160044, 2016.
\newblock \doi{10.1038/sdata.2016.44}.
\newblock URL \url{https://www.nature.com/articles/sdata201644}.

\bibitem[Tustison et~al.(2010)Tustison, Avants, Cook, Zheng, Egan, Yushkevich,
  and Gee]{tustison2010n4}
Nicholas~J. Tustison, Brian~B. Avants, Philip~A. Cook, Yuanjie Zheng, Alexander
  Egan, Paul~A. Yushkevich, and James~C. Gee.
\newblock {N4ITK}: Improved {N3} bias correction.
\newblock \emph{IEEE Transactions on Medical Imaging}, 29\penalty0
  (6):\penalty0 1310--1320, 2010.
\newblock \doi{10.1109/TMI.2010.2046908}.

\bibitem[Hoffmann et~al.(2024)Hoffmann, Hoopes, Greve, Fischl, and
  Dalca]{hoffmann2024synthmorph}
Malte Hoffmann, Andrew Hoopes, Douglas~N. Greve, Bruce Fischl, and Adrian~V.
  Dalca.
\newblock Anatomy-aware and acquisition-agnostic joint registration with
  {SynthMorph}.
\newblock \emph{Imaging Neuroscience}, 2:\penalty0 1--33, 2024.
\newblock \doi{10.1162/imag_a_00197}.

\bibitem[Fu et~al.(2025{\natexlab{b}})Fu, Dalca, Fischl, Moreno, and
  Hoffmann]{fu2025synthmorphrigid}
Jingru Fu, Adrian~V. Dalca, Bruce Fischl, Rodrigo Moreno, and Malte Hoffmann.
\newblock Learning accurate rigid registration for longitudinal brain {MRI}
  from synthetic data.
\newblock In \emph{IEEE International Symposium on Biomedical Imaging (ISBI)},
  pages 1--5, 2025{\natexlab{b}}.
\newblock \doi{10.1109/ISBI60581.2025.10980859}.
\newblock URL \url{https://arxiv.org/abs/2501.13010}.

\bibitem[Fonov et~al.(2011)Fonov, Evans, Botteron, Almli, McKinstry, and
  Collins]{fonov2011unbiased}
Vladimir Fonov, Alan~C. Evans, Kelly Botteron, C.~Robert Almli, Robert~C.
  McKinstry, and D.~Louis Collins.
\newblock Unbiased average age-appropriate atlases for pediatric studies.
\newblock \emph{NeuroImage}, 54\penalty0 (1):\penalty0 313--327, 2011.
\newblock \doi{10.1016/j.neuroimage.2010.07.033}.

\bibitem[Allen et~al.(2022)Allen, St-Yves, Wu, Breedlove, Prince, Dowdle, Nau,
  Caron, Pestilli, Charest, Hutchinson, Naselaris, and Kay]{allen2022nsd}
Emily~J. Allen, Ghislain St-Yves, Yihan Wu, Jesse~L. Breedlove, Jacob~S.
  Prince, Logan~T. Dowdle, Matthias Nau, Brad Caron, Franco Pestilli, Ian
  Charest, J.~Benjamin Hutchinson, Thomas Naselaris, and Kendrick Kay.
\newblock A massive {7T} {fMRI} dataset to bridge cognitive neuroscience and
  artificial intelligence.
\newblock \emph{Nature Neuroscience}, 25\penalty0 (1):\penalty0 116--126, 2022.
\newblock \doi{10.1038/s41593-021-00962-x}.

\bibitem[{Aging Adult Brain Connectome Consortium}(2025)]{aabc2025release1}
{Aging Adult Brain Connectome Consortium}.
\newblock {Aging Adult Brain Connectome} ({AABC}) release 1.
\newblock ConnectomeDB / {BALSA}, Washington University in St.~Louis, 2025.
\newblock URL
  \url{https://www.humanconnectome.org/study/hcp-lifespan-aging/document/aging-adult-brain-connectome-release-1}.

\bibitem[Bookheimer et~al.(2019)Bookheimer, Salat, Terpstra, Ances, Barch,
  Buckner, Burgess, Curtiss, Diaz-Santos, Elam, Fischl, Greve, Hagy, Harms,
  Hatch, Hedden, Hodge, Japardi, Kuhn, Ly, Smith, Somerville, U{\u{g}}urbil,
  van~der Kouwe, Van~Essen, Woods, and Yacoub]{bookheimer2019hcpaging}
Susan~Y. Bookheimer, David~H. Salat, Melissa Terpstra, Beau~M. Ances, Deanna~M.
  Barch, Randy~L. Buckner, Gregory~C. Burgess, Sandra~W. Curtiss, Mirella
  Diaz-Santos, Jennifer~Stine Elam, Bruce Fischl, Douglas~N. Greve, Hannah~A.
  Hagy, Michael~P. Harms, Olivia~M. Hatch, Trey Hedden, Cynthia Hodge, Kevin~C.
  Japardi, Taylor~P. Kuhn, Timothy~K. Ly, Stephen~M. Smith, Leah~H. Somerville,
  K{\^a}mil U{\u{g}}urbil, Andre van~der Kouwe, David Van~Essen, Roger~P.
  Woods, and Essa Yacoub.
\newblock The {Lifespan Human Connectome Project in Aging}: An overview.
\newblock \emph{NeuroImage}, 185:\penalty0 335--348, 2019.
\newblock \doi{10.1016/j.neuroimage.2018.10.009}.

\bibitem[Harms et~al.(2018)Harms, Somerville, Ances, Andersson, Barch,
  Bastiani, Bookheimer, Brown, Buckner, Burgess, Coalson, Chappell, Dapretto,
  Douaud, Fischl, Glasser, Greve, Hodge, Jamison, Jbabdi, Kandala, Li, Mair,
  Mangia, Marcus, Mascali, Moeller, Nichols, Robinson, Salat, Smith,
  Sotiropoulos, Terpstra, Thomas, Tisdall, Ugurbil, van~der Kouwe, Woods,
  Z{\"o}llei, Van~Essen, and Yacoub]{harms2018lifespan}
Michael~P. Harms, Leah~H. Somerville, Beau~M. Ances, Jesper Andersson,
  Deanna~M. Barch, Matteo Bastiani, Susan~Y. Bookheimer, Timothy~B. Brown,
  Randy~L. Buckner, Gregory~C. Burgess, Timothy~S. Coalson, Michael~A.
  Chappell, Mirella Dapretto, Gwena{\"e}lle Douaud, Bruce Fischl, Matthew~F.
  Glasser, Douglas~N. Greve, Cynthia Hodge, Keith~W. Jamison, Saad Jbabdi,
  Sridhar Kandala, Xiufeng Li, Ross~W. Mair, Silvia Mangia, Daniel Marcus,
  Daniele Mascali, Steen Moeller, Thomas~E. Nichols, Emma~C. Robinson, David~H.
  Salat, Stephen~M. Smith, Stamatios~N. Sotiropoulos, Melissa Terpstra,
  Kathleen~M. Thomas, M.~Dylan Tisdall, Kamil Ugurbil, Andre van~der Kouwe,
  Roger~P. Woods, Lilla Z{\"o}llei, David~C. Van~Essen, and Essa Yacoub.
\newblock Extending the {Human Connectome Project} across ages: Imaging
  protocols for the {Lifespan Development} and {Aging} projects.
\newblock \emph{NeuroImage}, 183:\penalty0 972--984, 2018.
\newblock \doi{10.1016/j.neuroimage.2018.09.060}.

\bibitem[Van~Essen et~al.(2017)Van~Essen, Smith, Glasser, Elam, Donahue,
  Dierker, Reid, Coalson, and Harwell]{vanessen2017balsa}
David~C. Van~Essen, John Smith, Matthew~F. Glasser, Jennifer Elam, Chad~J.
  Donahue, Donna~L. Dierker, Erin~K. Reid, Timothy Coalson, and John Harwell.
\newblock The {Brain Analysis Library of Spatial maps and Atlases} ({BALSA})
  database.
\newblock \emph{NeuroImage}, 144:\penalty0 270--274, 2017.
\newblock \doi{10.1016/j.neuroimage.2016.04.002}.

\bibitem[Marek et~al.(2011)Marek, Jennings, Lasch, Siderowf, Tanner, Simuni,
  Coffey, Kieburtz, Flagg, Chowdhury, Poewe, Mollenhauer, Sherer, Frasier,
  Meunier, Rudolph, Casaceli, Seibyl, Mendick, Schuff, Zhang, Toga, Crawford,
  Ansbach, De~Blasio, Piovella, Trojanowski, Shaw, Singleton, Hawkins,
  Eberling, Brooks, Russell, Leary, Factor, Sommerfeld, Hogarth, Pighetti,
  Williams, Standaert, Guthrie, Hauser, Delgado, Jankovic, Hunter, Stern, Tran,
  Leverenz, Baca, Frank, Thomas, Richard, Deeley, Rees, Sprenger, Lang, Shill,
  Obradov, Fernandez, Winters, Berg, Gauss, Galasko, Fontaine, Mari,
  Gerstenhaber, Brooks, Malloy, Barone, Longo, Comery, Ravina, Grachev,
  Gallagher, Collins, Widnell, Ostrowizki, Fontoura, Ho, Luthman, van~der Brug,
  Reith, and Taylor]{marek2011ppmi}
Kenneth Marek, Danna Jennings, Shirley Lasch, Andrew Siderowf, Caroline Tanner,
  Tanya Simuni, Chris Coffey, Karl Kieburtz, Emily Flagg, Sohini Chowdhury,
  Werner Poewe, Brit Mollenhauer, Todd Sherer, Mark Frasier, Claire Meunier,
  Alice Rudolph, Cindy Casaceli, John Seibyl, Susan Mendick, Norbert Schuff,
  Ying Zhang, Arthur Toga, Karen Crawford, Alison Ansbach, Pasquale De~Blasio,
  Michele Piovella, John Trojanowski, Les Shaw, Andrew Singleton, Keith
  Hawkins, Jamie Eberling, Deborah Brooks, David Russell, Laura Leary, Stewart
  Factor, Barbara Sommerfeld, Penelope Hogarth, Emily Pighetti, Karen Williams,
  David Standaert, Stephanie Guthrie, Robert Hauser, Holly Delgado, Joseph
  Jankovic, Christine Hunter, Matthew Stern, Baochan Tran, Jim Leverenz, Marne
  Baca, Sam Frank, Cathi-Ann Thomas, Irene Richard, Cheryl Deeley, Linda Rees,
  Fabienne Sprenger, Elisabeth Lang, Holly Shill, Sanja Obradov, Hubert
  Fernandez, Adrienna Winters, Daniela Berg, Katharina Gauss, Douglas Galasko,
  Deborah Fontaine, Zoltan Mari, Melissa Gerstenhaber, David Brooks, Sophie
  Malloy, Paolo Barone, Katia Longo, Tom Comery, Bernard Ravina, Igor Grachev,
  Kim Gallagher, Michelle Collins, Katherine~L. Widnell, Suzanne Ostrowizki,
  Paulo Fontoura, Tony Ho, Johan Luthman, Marcel van~der Brug, Alastair~D.
  Reith, and Peggy Taylor.
\newblock The {Parkinson Progression Marker Initiative} ({PPMI}).
\newblock \emph{Progress in Neurobiology}, 95\penalty0 (4):\penalty0 629--635,
  2011.
\newblock \doi{10.1016/j.pneurobio.2011.09.005}.

\bibitem[Di~Martino et~al.(2014)Di~Martino, Yan, Li, Denio, Castellanos,
  Alaerts, Anderson, Assaf, Bookheimer, Dapretto, Deen, Delmonte, Dinstein,
  Ertl-Wagner, Fair, Gallagher, Kennedy, Keown, Keysers, Lainhart, Lord, Luna,
  Menon, Minshew, Monk, Mueller, M{\"u}ller, Nebel, Nigg, O'Hearn, Pelphrey,
  Peltier, Rudie, Sunaert, Thioux, Tyszka, Uddin, Verhoeven, Wenderoth,
  Wiggins, Mostofsky, and Milham]{dimartino2014abide}
Adriana Di~Martino, Chao-Gan Yan, Qingyang Li, Erin Denio, Francisco~X.
  Castellanos, Kaat Alaerts, Jeffrey~S. Anderson, Michal Assaf, Susan~Y.
  Bookheimer, Mirella Dapretto, Ben Deen, Sonja Delmonte, Ilan Dinstein, Birgit
  Ertl-Wagner, Damien~A. Fair, Louise Gallagher, Daniel~P. Kennedy,
  Christopher~L. Keown, Christian Keysers, Janet~E. Lainhart, Catherine Lord,
  Beatriz Luna, Vinod Menon, Nancy Minshew, Christopher~S. Monk, Sophia
  Mueller, Ralph-Axel M{\"u}ller, Mary~Beth Nebel, Joel~T. Nigg, Kirsten
  O'Hearn, Kevin~A. Pelphrey, Scott~J. Peltier, Jeffrey~D. Rudie, Stefan
  Sunaert, Marc Thioux, J.~Michael Tyszka, Lucina~Q. Uddin, Judith~S.
  Verhoeven, Nicole Wenderoth, Jillian~L. Wiggins, Stewart~H. Mostofsky, and
  Michael~P. Milham.
\newblock The autism brain imaging data exchange: towards a large-scale
  evaluation of the intrinsic brain architecture in autism.
\newblock \emph{Molecular Psychiatry}, 19\penalty0 (6):\penalty0 659--667,
  2014.
\newblock \doi{10.1038/mp.2013.78}.

\bibitem[{The ADHD-200 Consortium}(2012)]{adhd200consortium2012}
{The ADHD-200 Consortium}.
\newblock The {ADHD-200 Consortium}: A model to advance the translational
  potential of neuroimaging in clinical neuroscience.
\newblock \emph{Frontiers in Systems Neuroscience}, 6:\penalty0 62, 2012.
\newblock \doi{10.3389/fnsys.2012.00062}.

\bibitem[Thomas et~al.(2022)Thomas, R{\'e}, and
  Poldrack]{thomas2022selfsupervised}
Armin~W. Thomas, Christopher R{\'e}, and Russell~A. Poldrack.
\newblock Self-supervised learning of brain dynamics from broad neuroimaging
  data.
\newblock In \emph{Advances in Neural Information Processing Systems
  (NeurIPS)}, volume~35, pages 21255--21269, 2022.
\newblock URL \url{https://arxiv.org/abs/2206.11417}.

\bibitem[Hoffmann et~al.(2022)Hoffmann, Borgeaud, Mensch, Buchatskaya, Cai,
  Rutherford, de~Las~Casas, Hendricks, Welbl, Clark, Hennigan, Noland,
  Millican, van~den Driessche, Damoc, Guy, Osindero, Simonyan, Elsen, Vinyals,
  Rae, and Sifre]{hoffmann2022compute}
Jordan Hoffmann, Sebastian Borgeaud, Arthur Mensch, Elena Buchatskaya, Trevor
  Cai, Eliza Rutherford, Diego de~Las~Casas, Lisa~Anne Hendricks, Johannes
  Welbl, Aidan Clark, Thomas Hennigan, Eric Noland, Katherine Millican, George
  van~den Driessche, Bogdan Damoc, Aurelia Guy, Simon Osindero, Kar{\'e}n
  Simonyan, Erich Elsen, Oriol Vinyals, Jack Rae, and Laurent Sifre.
\newblock An empirical analysis of compute-optimal large language model
  training.
\newblock In \emph{Advances in Neural Information Processing Systems},
  volume~35, pages 30016--30030. Curran Associates, Inc., 2022.
\newblock \doi{10.52202/068431-2176}.
\newblock URL \url{https://arxiv.org/abs/2203.15556}.

\bibitem[Sutton(2019)]{sutton2019bitter}
Richard~S. Sutton.
\newblock The bitter lesson, 2019.
\newblock URL \url{http://www.incompleteideas.net/IncIdeas/BitterLesson.html}.

\bibitem[van~der Maaten and Hinton(2008)]{vandermaaten2008tsne}
Laurens van~der Maaten and Geoffrey Hinton.
\newblock Visualizing data using {t-SNE}.
\newblock \emph{Journal of Machine Learning Research}, 9\penalty0
  (86):\penalty0 2579--2605, 2008.
\newblock URL \url{https://www.jmlr.org/papers/v9/vandermaaten08a.html}.

\bibitem[Jenkinson et~al.(2002)Jenkinson, Bannister, Brady, and
  Smith]{jenkinson2002mcflirt}
Mark Jenkinson, Peter Bannister, Michael Brady, and Stephen Smith.
\newblock Improved optimization for the robust and accurate linear registration
  and motion correction of brain images.
\newblock \emph{NeuroImage}, 17\penalty0 (2):\penalty0 825--841, 2002.
\newblock \doi{10.1006/nimg.2002.1132}.

\bibitem[Power et~al.(2012)Power, Barnes, Snyder, Schlaggar, and
  Petersen]{power2012motion}
Jonathan~D. Power, Kelly~A. Barnes, Abraham~Z. Snyder, Bradley~L. Schlaggar,
  and Steven~E. Petersen.
\newblock Spurious but systematic correlations in functional connectivity {MRI}
  networks arise from subject motion.
\newblock \emph{NeuroImage}, 59\penalty0 (3):\penalty0 2142--2154, 2012.
\newblock \doi{10.1016/j.neuroimage.2011.10.018}.
\newblock URL \url{https://pubmed.ncbi.nlm.nih.gov/22019881/}.

\bibitem[Varoquaux(2018)]{varoquaux2018crossvalidation}
Ga{\"e}l Varoquaux.
\newblock Cross-validation failure: Small sample sizes lead to large error
  bars.
\newblock \emph{NeuroImage}, 180:\penalty0 68--77, 2018.
\newblock \doi{10.1016/j.neuroimage.2017.06.061}.
\newblock URL \url{https://pubmed.ncbi.nlm.nih.gov/28655633/}.

\bibitem[Schaefer et~al.(2018)Schaefer, Kong, Gordon, Laumann, Zuo, Holmes,
  Eickhoff, and Yeo]{schaefer2018local}
Alexander Schaefer, Ru~Kong, Evan~M. Gordon, Timothy~O. Laumann, Xi-Nian Zuo,
  Avram~J. Holmes, Simon~B. Eickhoff, and B.~T.~Thomas Yeo.
\newblock Local-global parcellation of the human cerebral cortex from intrinsic
  functional connectivity {MRI}.
\newblock \emph{Cerebral Cortex}, 28\penalty0 (9):\penalty0 3095--3114, 2018.
\newblock \doi{10.1093/cercor/bhx179}.

\bibitem[Yeo et~al.(2011)Yeo, Krienen, Sepulcre, Sabuncu, Lashkari,
  Hollinshead, Roffman, Smoller, Z{\"o}llei, Polimeni, Fischl, Liu, and
  Buckner]{yeo2011organization}
B.~T.~Thomas Yeo, Fenna~M. Krienen, Jorge Sepulcre, Mert~R. Sabuncu, Danial
  Lashkari, Marisa Hollinshead, Joshua~L. Roffman, Jordan~W. Smoller, Lilla
  Z{\"o}llei, Jonathan~R. Polimeni, Bruce Fischl, Hesheng Liu, and Randy~L.
  Buckner.
\newblock The organization of the human cerebral cortex estimated by intrinsic
  functional connectivity.
\newblock \emph{Journal of Neurophysiology}, 106\penalty0 (3):\penalty0
  1125--1165, 2011.
\newblock \doi{10.1152/jn.00338.2011}.

\end{thebibliography}
}

\appendix
\raggedbottom
\section{Appendix}\label{sec:appendix}

\subsection{Corpus construction and audit}\label{sec:corpus-details}

The July 2026 listing of the OpenNeuro mirror, after discarding accessions that declare a non-human
species, held $1{,}741$ accessions and $108{,}274$ accession--subject-label pairs. A header-only
screen kept the $37{,}128$ with a publicly readable T1w image (unauthenticated S3 access) and
at least one BOLD run of $50$ or more frames, and rejected T1w images whose field of view was too
small to be a whole human brain. From one seeded shuffle of those eligible pairs we
drew $32$ batches with a nominal target of $1{,}000$ records each, capped each subject at $20$ BOLD runs, and dropped runs
covering under $60\%$ of the anatomical brain. Sampling stopped at $32$ batches rather than exhausting the
eligible pool, so $5{,}694$ eligible subjects were never drawn, and a further $776$ drawn subjects failed during preprocessing. From batch $20$ on, batches followed a fixed order of the remaining pairs that placed earlier failures first, so batch $20$ retried about $566$ previously failed subjects and kept only $485$ records. Because each batch's window over that shuffle was recomputed by re-scanning the live archive, $62$ subjects at the boundary between two consecutive batches were assigned to both, so each was preprocessed and stored twice ($59$ of the $62$ pairs have identical file sizes). We kept both copies, so these subjects are sampled at double weight during pretraining, and the $29{,}740$ training records correspond to $29{,}678$ distinct within-study subject IDs. Each of the $29{,}740$ training records and $980$ held-out records contains a $1$~mm
T1w image and up to $20$ BOLD runs. BOLD values are stored as int8 at in-mask voxels with a
one-second output sampling interval. The in-mask voxels cover the whole brain within the BOLD field of view, and each record also stores the SynthSeg label of every stored BOLD and T1w voxel, so subcortical and cerebellar signals remain available to future models even though ours reads only cortical grey matter.

For the duration audit, we read the metadata for every BOLD run in the $29{,}740$ OpenNeuro
training records and in both $880$-participant HCP-YA stores (native-space and MNI), checking each
frame count against the stored array dimensions. All runs had a one-second output sampling
interval. We count repeated subject records separately because training samples each record
separately.

\begin{table}[ht]
\centering
\small
\begin{tabular}{@{}ll@{}}
\toprule
\multicolumn{2}{@{}l}{\emph{Scale}} \\
Training records & 29,740 (29,678 distinct within-study IDs) \\
Studies & 837 \\
Stored size & 15.56~TB of training files \\
BOLD duration & 22,373~h \\
BOLD runs & 172,614 \\
\addlinespace
\multicolumn{2}{@{}l}{\emph{Heterogeneity}} \\
Within-study IDs/study & median 23 (p95 102, max 983); 135 studies $\geq 50$ \\
Source-run task labels & 1,319 distinct, 82\% in one study only \\
Rest-labeled source runs & 13\% of runs, in 209 studies (25\%) \\
Acquired TR & median 2.0~s (p5 0.68, p95 3.0) \\
\addlinespace
\multicolumn{2}{@{}l}{\emph{Participants}} \\
Age recorded & 55\% of records; median 24~y (p5--p95 16--67) \\
Sex recorded & 54\% of records, 97\% of them as F/M \\
\bottomrule
\end{tabular}
\vspace{0.5em}
\caption{\textbf{OpenNeuro corpus summary.} Counts cover the $29{,}740$ training records and exclude the validation split. Task, age, and sex fields are counted as supplied by each study without cross-study harmonization. BOLD duration and run count come from the stored run metadata. The public release omits the $21$ accessions since withdrawn from OpenNeuro.}
\label{tab:corpus}
\end{table}

OpenNeuro varies in acquisition, cohort, and task composition (Table~\ref{tab:corpus}). HCP-YA instead uses one
Connectome Skyra, one protocol, and a fixed paradigm set. Age and sex are recorded for only $55\%$ and $54\%$ of records, respectively.
The build manifest lists $173{,}975$ selected source runs, of which $172{,}614$ were written to the store.
Source-label statistics describe the selected runs, while duration and subset counts describe the
stored runs, which contain $1{,}312$ distinct task labels.

For Figure~\ref{fig:atlas}, computed over training and held-out records, we $L_2$-normalized
study--subject-label--task means and reduced them to $50$ principal components
($91.2\%$ variance explained) before applying $t$-SNE \cite{vandermaaten2008tsne} with Euclidean distance, perplexity $30$,
and PCA initialization. Sampling and PCA used seed $42$. The $t$-SNE layout itself was left
unseeded and read qualitatively.

Validation holds out $980$ within-study subject IDs across $448$ studies. No study--subject-ID pair
appears in both splits. However, $447$ of those studies also occur in training, so validation tests new within-study
IDs rather than unseen studies; one study is validation-only, so the store spans $838$ accessions
in total. No benchmark scan itself appears in OpenNeuro pretraining. Task21
is not fully participant- or paradigm-disjoint from OpenNeuro pretraining: two DMCC accessions re-scan at least $31$ HCP-YA participants,
and two IBC accessions administer the HCP task battery to different participants. These accessions
remain in training and are flagged in the manifest. The audit covered the HCP task battery; stimulus
classes for the other benchmarks were not adjudicated. HCP-YA pretraining data also include Task21
probe-training runs; probe validation and test participants and scans are held out.

Source versions were not pinned. By the 17 August 2026 audit, $21$ accessions had been withdrawn from OpenNeuro, so the public mirror could no longer reconstruct the training corpus exactly. We remove these $21$ studies from the public release, which keeps $817$ of the $838$ stored accessions: $30{,}222$ shards ($29{,}256$ training and $966$ held-out) with $22{,}083$~h of training BOLD. Its manifests document the full training corpus used here. The corpus is released under CC0~1.0 (\texttt{s3://openneuro/v1/}, with access instructions in the code repository), the encoder weights of all $19$ pretraining runs under CC~BY-NC~4.0 (\href{https://huggingface.co/medarc/native-fmri-pretraining}{huggingface.co/medarc/native-fmri-pretraining}), and the code under the MIT license.

\subsection{Why each preprocessing step is kept}\label{sec:prep-rationale}
The same preprocessing code prepares every native-space store. We keep a step only when the model or the released data needs its output.
\emph{N4 bias correction} \cite{tustison2010n4} flattens the slow intensity variation that receive coils leave across the T1w image. The corrected image feeds segmentation and registration and is the T1w layer stored in every record. SynthSeg is trained with simulated bias fields \cite{billot2023synthseg}, so this step may be removable for the masks alone; we did not test that. BOLD runs need no bias correction, because each voxel's time series is later z-scored, which divides out any fixed gain at that voxel.
\emph{SynthSeg} \cite{billot2023synthseg} segments brain MRI of any contrast and resolution without retraining, which suits an archive of many scanners and protocols. Its labels give each subject's own brain, grey-matter and cortical grey-matter masks, and the cortical mask selects the voxels the model reads. It also screens subjects: a segmentation with fewer than $100{,}000$ brain voxels rejects the subject.
\emph{Skull stripping} masks the T1w image with the SynthSeg segmentation, so the rigid fit matches brain to template brain and the stored T1w image contains no face or skull.
\emph{Rigid T1w-to-template registration} \cite{hoffmann2024synthmorph,fu2025synthmorphrigid} puts every brain in the same orientation and position on one $2$~mm grid, so patches come from a common lattice and their millimeter coordinates are comparable across subjects. Six degrees of freedom keep each brain's size and shape; an affine fit would rescale every brain toward the template's size.
\emph{MCFLIRT motion correction} \cite{jenkinson2002mcflirt} realigns every BOLD volume to the run mean. Without it, a voxel's time series mixes signal from neighboring tissue as the head moves, and head motion produces spurious but systematic correlations in fMRI \cite{power2012motion}. It also yields the mean BOLD image used in the next step.
\emph{Rigid BOLD-to-T1w registration}, again with SynthMorph, aligns each run's mean BOLD image to the T1w image, so the T1w-derived masks apply to the BOLD data. SynthMorph is trained to register images of different contrasts \cite{hoffmann2024synthmorph}, which this BOLD-to-T1w fit requires.
\emph{One composed resampling.} The per-volume motion, BOLD-to-T1w and T1w-to-template transforms are multiplied into one affine per volume, so each volume is interpolated once rather than three times; every extra interpolation would blur the data further.
\emph{Field-of-view masks} intersect each run's tissue masks with the voxels that run imaged, and a record stores only voxels imaged by at least one of its runs, so tissue outside every field of view is never stored as empty signal. Runs covering under $60\%$ of the brain are dropped (Appendix~\ref{sec:corpus-details}).
We omit susceptibility-distortion correction, which needs field maps that many studies do not share, as well as gradient-nonlinearity correction, slice-timing correction, nuisance regression, spatial smoothing, surface reconstruction and nonlinear normalization. Temporal processing is described in Appendix~\ref{sec:temporal}.

\subsection{Pretraining and benchmark-input details}\label{sec:training-details}

A cell enters the tiling when more than $10\%$ of its voxels fall inside the subject's cortical grey-matter mask (SynthSeg left and right cerebral-cortex labels, restricted to the BOLD field of view). The $96$ context and $32$ target cells are a fixed budget, so a larger brain offers more
candidate cells but no more tokens. Each cell's $16$ frames split into four four-frame patches, so the encoder sees $384$ tokens;
it is $24$ blocks of width $1024$ with no class or register token. The decoder is $12$ blocks of
width $512$, cross-attending from learned queries at the target cells' coordinates, and the
reconstruction loss is taken over cortical grey-matter voxels. At evaluation the encoder reads every in-mask cell, padded to a fixed capacity, rather
than a $96$-cell sample. At both pretraining and evaluation, each clip is additionally z-scored per frame across cortical grey-matter voxels and clipped to $\pm3$.

CortexMAE-V \cite{lane2025cortexmae}, the published volumetric model in Table~\ref{tab:arc}, differs
from ours in two ways that matter here. It masks $90\%$ of an $8^3$-voxel cortical patch grid in tubes
and reconstructs every masked token, whereas our cross-attending decoder leaves the target count free
and scores a $32$-cell sample of the masked set. It also positions patches on a common template
grid, whereas our relative millimeter positions let one model read both native and MNI data. We did not test which difference explains CortexMAE-V's lead over row~1 on Task21, NSD, and the three clinical tasks. We suspect the template grid matters most: on MNI data, a fixed grid position identifies the same cortical region in every subject, whereas relative positions leave the model to infer region identity from the signal, and these targets likely depend on region-specific patterns. Dense reconstruction, which gives more training signal per sample, is a second candidate. CortexMAE-V's larger pretraining set ($2{,}058$ vs.\ $1{,}482$~h) seems a less likely cause, since more data helped age and sex most in our scaling runs, and CortexMAE-V scores lower than row~1 on age.

\paragraph{Temporal resampling.}\label{sec:temporal}
Every BOLD run, whether used for pretraining or evaluation and in either space, goes through the same temporal step after the spatial resample. Each voxel is z-scored over the run (over an evaluation window for some benchmarks; see Benchmark inputs) at its acquired repetition time (TR) and then resampled onto a $1$~s grid. The grid's first sample falls on the first acquired volume, and the grid stops at the last acquired volume. If the TR is shorter than $1$~s, the series is first low-pass filtered with the anti-aliasing filter of \texttt{scipy.signal.decimate}. This is an order-$8$ Chebyshev type-I filter with $0.05$~dB ripple and a $0.4$~Hz cutoff, $80\%$ of the new Nyquist frequency. It is applied forward and backward, so it has zero phase and does not shift event timing. Its passband deviates by at most $0.1$~dB up to $0.4$~Hz, and it attenuates $0.5$~Hz by at least $52$~dB for any TR of $0.3$~s or more ($102$~dB at HCP-YA's $0.72$~s). A cubic spline then interpolates the series onto the grid. Runs already at $1$~s are not resampled, and longer TRs are interpolated without filtering; only the three multi-site diagnosis benchmarks add a common low-pass filter (below). Our pipeline adds no slice-timing correction, detrending, or high-pass filtering, and the model is never given the TR. Each run's TR is read from its BIDS \texttt{RepetitionTime} sidecar, or from the NIfTI header when no sidecar gives one.

\paragraph{Event timing.}
Task21 and NSD clips follow the Brainmarks clip definitions \cite{lane2025cortexmae}. Each clip is the $16$ frames that start at frame $\lfloor \mathrm{onset}\rfloor$, where onsets are counted in seconds from the first volume. A clip therefore starts up to $1$~s before its event ($0.42$~s on average for Task21). Clips that would run past the end of the resampled run are dropped. Because the filter has zero phase and the resampling grid is anchored to the first volume, resampling does not move events relative to the BOLD signal. Clips are not cut at condition boundaries or shifted for hemodynamic delay; the label is the condition at clip onset. For Task21, onsets are HCP block onsets. Across the $28{,}071$ clips of the Brainmarks Task21 index, the labeled block covers $14.3$ of the $16$~s on average. MOTOR blocks ($12$~s) and LANGUAGE math blocks (median $12.6$~s) are shorter than a clip, so those clips extend past the labeled block. $20.7\%$ of clips reach into another Task21 condition, by $0.75$~s on average among them. NSD presents an image every $4$~s ($3$~s on, $1$~s off), and in the MNI inputs its onsets fall on integer frames of the $1$~s series that NSD distributes. A clip is labeled with the category of the image shown at its onset, yet $98.3\%$ of the $43{,}347$ training, validation, and test clips also contain later images ($2.7$ on average). Pretraining uses no events: each run is cut into consecutive, non-overlapping $16$~s clips that start at its first frame.

\paragraph{Acquired TRs.}
Resampling makes a four-frame patch always cover $4$~s. It does not equalize the information a patch carries: a patch holds $4/\mathrm{TR}$ acquired samples, and the stored series carries no information above $1/(2\,\mathrm{TR})$~Hz, or above $0.4$~Hz for TRs under $1$~s. Table~\ref{tab:tr} gives the acquired TRs in the OpenNeuro training corpus. The corpus contains more than $200$ distinct TR values with a median of $2$~s, and $93\%$ of the stored hours were acquired at TRs from $0.72$ to $3$~s. Most hours ($75.9\%$) were acquired at TRs above $1$~s, so their $1$~s frames are interpolated. A typical patch therefore contains two acquisitions, and the $0.7\%$ of hours acquired at TR above $4$~s give a patch less than one. The stored time axis is wrong or unverified for $5.6$~h ($0.02\%$ of stored hours): $20$ runs from one study were stored without resampling although the study's sidecars give a $1.489$~s TR, $31$ runs from another were stored with an unknown TR, and about $100$ runs have implausible recorded TRs below $0.1$~s. HCP-YA pretraining data are all acquired at $0.72$~s and downsampled. Among the benchmarks, Task21 ($0.72$~s) and AABC ($0.8$~s, whose $500$-frame window becomes $400$ frames) are downsampled. NSD is acquired at $1.6$~s, but NSD distributes its $1$~mm preparation already interpolated to $1$~s~\cite{allen2022nsd}, so our step does not resample the MNI evaluation data. PPMI, ABIDE, and ADHD-200 combine sites with different TRs. Before resampling, every run of these three benchmarks with a TR under $3$~s is low-pass filtered with the same filter design at $80\%$ of the $3$~s Nyquist frequency ($0.13$~Hz), which limits every site to the bandwidth of a $3$~s acquisition. Because the model is never given the TR, long-TR runs reach it as smoother, partly interpolated reconstruction targets. We did not test whether this affects pretraining or scaling.

\begin{table}[ht]
\centering\small
\begin{tabular}{@{}lrrrcc@{}}
\toprule
Acquired TR (s) & Runs & \% & Hours (\%) & Samples / $4$~s patch & Max.\ freq.\ (Hz) \\
\midrule
$<0.8$ & 12{,}604 & 7.2 & 1{,}469 (6.6) & $>5$ & 0.40$^\ast$ \\
$[0.8,1.0)$ & 8{,}897 & 5.1 & 1{,}114 (5.0) & 4--5 & 0.40$^\ast$ \\
$1.0$ & 21{,}162 & 12.2 & 2{,}810 (12.6) & 4 & 0.50 \\
$(1.0,2.0)$ & 37{,}690 & 21.7 & 5{,}124 (22.9) & 2--4 & 0.25--0.50 \\
$2.0$ & 63{,}956 & 36.8 & 7{,}681 (34.3) & 2 & 0.25 \\
$(2.0,3.0]$ & 27{,}529 & 15.8 & 3{,}829 (17.1) & 1.3--2 & 0.17--0.25 \\
$>3.0$ & 2{,}093 & 1.2 & 342 (1.5) & $<1.3$ & $<0.17$ \\
\midrule
HCP-YA ($0.72$) & 15{,}383 & 100 & 1{,}482 (100) & 5.6 & 0.40$^\ast$ \\
\bottomrule
\end{tabular}
\vspace{0.5em}
\caption{\textbf{Acquired repetition times in the OpenNeuro training corpus and HCP-YA.} All runs are stored at $1$~s. OpenNeuro run counts cover the $173{,}975$ selected source runs. OpenNeuro hours are the $22{,}373$ stored hours: $95.3\%$ are attributed to a TR exactly, and the rest, in records that mix TRs, are divided among each record's runs (by estimated frames where available, otherwise equally). $44$ runs ($5$~h) have no recoverable TR. $^\ast$Anti-aliasing cutoff; otherwise the Nyquist frequency of the acquired TR.}
\label{tab:tr}
\end{table}

\paragraph{Optimization.}
Pretraining uses AdamW \cite{loshchilov2019adamw} with a peak learning rate of
$7.1\times10^{-5}$, weight decay $0.05$, batch $128$, $5{,}000$ warmup steps, and cosine decay, for
$200{,}000$ updates on every pretraining corpus. In the HCP-YA pipeline comparison the MNI store has two
more runs than the native-space store ($427$ frames); both conditions train for the same number of
updates regardless.

\paragraph{Limitation: fixed training budget.}\label{sec:convergence}
Every run trains for $200{,}000$ updates, so our scaling results hold for this budget only. The loader draws subjects uniformly with replacement and reads every non-overlapping $16$~s clip of each drawn subject, so smaller corpora are revisited more often (Table~\ref{tab:convergence}). We kept only final checkpoints, so probe scores during training are not available, but the reconstruction losses logged during training (on training clips, and every $5{,}000$ updates on a fixed sample of $4{,}096$ held-out clips) suggest that longer training could help the larger corpora. The $747$~h model has the lowest training loss of the OpenNeuro models but the highest held-out loss, a sign of overfitting at $155$ passes; from $2{,}984$~h up, training loss changes little with corpus size. Held-out loss was still falling at $200$k updates in every OpenNeuro run, by $0.0011$ ($747$~h) to $0.0025$ (full corpus) over the last $50$k updates, though only slightly in the last $10$k as the cosine schedule reaches its floor of $1\%$ of the peak learning rate. The full corpus's held-out advantage over the subsets of up to $2{,}984$~h grew over training, from $0.0019$ at $50$k updates to $0.0087$ at $200$k over the $747$~h subset and from $0.0006$ to $0.0018$ over the $2{,}984$~h subset; the $5{,}919$ and $11{,}837$~h subsets ended within $0.0006$ of it. A single pass over all $332{,}446$ held-out OpenNeuro clips at $200$k updates, available for $16$ of the $19$ runs, gives the same ordering. These differences are small, and reconstruction loss need not track probe scores: the HCP-YA models have much higher loss on the fixed held-out OpenNeuro sample ($0.873$ and $0.893$) than any OpenNeuro model ($0.832$--$0.840$) yet similar probe scores (Table~\ref{tab:arc}).

\begin{table}[ht]
\centering\footnotesize
\setlength{\tabcolsep}{3pt}
\begin{tabular}{@{}lrr cccc cccc@{}}
\toprule
& & & \multicolumn{4}{c}{Training loss} & \multicolumn{4}{c}{Held-out loss} \\
\cmidrule(lr){4-7}\cmidrule(l){8-11}
Corpus & Hours & Passes & 50k & 100k & 150k & 200k & 50k & 100k & 150k & 200k \\
\midrule
OpenNeuro & 747 & 154.8 & 0.8748 & 0.8568 & 0.8441 & 0.8410 & 0.8569 & 0.8454 & 0.8414 & 0.8403 \\
OpenNeuro & 1{,}520 & 76.1 & 0.8758 & 0.8620 & 0.8528 & 0.8491 & 0.8555 & 0.8427 & 0.8366 & 0.8347 \\
OpenNeuro & 2{,}984 & 38.8 & 0.8785 & 0.8623 & 0.8566 & 0.8537 & 0.8556 & 0.8421 & 0.8356 & 0.8334 \\
OpenNeuro & 5{,}919 & 19.5 & 0.8769 & 0.8633 & 0.8543 & 0.8543 & 0.8552 & 0.8413 & 0.8345 & 0.8322 \\
OpenNeuro & 11{,}837 & 9.8 & 0.8770 & 0.8629 & 0.8577 & 0.8570 & 0.8555 & 0.8414 & 0.8344 & 0.8320 \\
OpenNeuro & 22{,}373 & 5.2 & 0.8744 & 0.8626 & 0.8548 & 0.8548 & 0.8550 & 0.8412 & 0.8341 & 0.8316 \\
\midrule
HCP-YA (native) & 1{,}482 & 78.0 & 0.9318 & 0.9226 & 0.9177 & 0.9157 & 0.9316 & 0.9241 & 0.9205 & 0.9192 \\
HCP-YA (MNI) & 1{,}482 & 78.0 & 0.9648 & 0.9591 & 0.9568 & 0.9557 & 0.9648 & 0.9601 & 0.9580 & 0.9574 \\
\bottomrule
\end{tabular}
\vspace{0.5em}
\caption{\textbf{Reconstruction loss under the fixed budget of $200{,}000$ updates.} Passes are $25.6$M clips divided by the corpus's number of non-overlapping $16$~s clips. Training loss is averaged over the $5{,}000$ updates ending at each step. Held-out loss uses a fixed sample of $4{,}096$ clips from held-out OpenNeuro subjects or, for HCP-YA rows, from $100$ held-out HCP-YA participants in the same preparation. Values are means over seeds $42$ and $43$; runs with the same seed score the same held-out clips. Training loss uses other clips and stochastic depth, so compare it across rows, not with held-out loss. Lower is better.}
\label{tab:convergence}
\end{table}

\paragraph{Pipeline timing.}
We timed the pipeline end to end on one CPU core, with the OMP, ITK, BLAS, MKL and NumExpr thread
pools all pinned to one, on inputs already staged to local disk, so the figures exclude download and
upload. They count both the preprocessing script and the int8 packing step. The fixed per-subject
cost is dominated by SynthSeg and N4 bias correction; the per-run cost by motion correction and the
mean-BOLD-to-T1w registration. The single composed resample is only $7$--$8$~s of a run's ${\sim}130$~s:
the expense is registration, not interpolation. Peak resident memory was
$14.5$~GB, so one core does not imply a small machine. Training records carry a median of four BOLD
runs and a mean of $5.8$, capped at $20$. The pipeline took $14$~min for one timed subject (four runs, $911$ frames); for comparison, published single-thread timings for SynthMorph are $887$~s for nonlinear and $72$~s for affine registration \cite{hoffmann2024synthmorph}. The timings are single replicates on two subjects, and
repeated SynthSeg runs on one T1w image varied by about $5\%$; the run used the pipeline's default
settings, since the exact flags of the original build job were not recoverable. These measurements establish practical runtime for the sampled inputs, rather than a controlled speedup against other pipelines on identical hardware.

\paragraph{Compute.}
All GPU jobs ran on NVIDIA H100 80GB GPUs. Including interrupted and resumed jobs, the $19$ pretraining runs took $1{,}618$ H100-hours ($60$--$123$ per run, mean $85$). Evaluating them on the seven targets under both evaluation preparations took about $1{,}100$ H100-hours, and held-out validation after training about $20$. With the per-subject, per-run and per-frame costs of Section~\ref{sec:methods}, preparing the $29{,}740$ OpenNeuro training records takes about $10{,}000$ single-core CPU-hours. The OpenNeuro build jobs were allocated about $87{,}000$ core-hours, because most reserved a whole node but ran fewer subjects at once than it had cores, and also downloaded and uploaded data. These figures exclude exploratory runs not reported in the paper.

\paragraph{Benchmark inputs.}
The MNI benchmark inputs in the main analysis keep each benchmark's own nonlinear normalization. HCP-YA uses the HCP minimally preprocessed MNINonLinear volumes and AABC the ICA-FIX-cleaned rest concatenation, both normalized to FSL MNI152NLin6Asym \cite{glasser2013minimal,harms2018lifespan}. PPMI, ABIDE, and ADHD-200 use fMRIPrep MNI152NLin6Asym derivatives \cite{esteban2019fmriprep}. For NSD, we warp its $1$~mm functional time series with the functional-to-MNI transform it supplies \cite{allen2022nsd}. We do not re-register these scans. We resample them onto a $2$~mm grid spanning the FSL MNI152 field of view, carry each subject's SynthSeg segmentation through the benchmark's own warp to obtain its cortical grey-matter mask, and apply the temporal step above. For the MNI versions of PPMI, ABIDE, and ADHD-200, only the first $310$~s of each run (the $300$~s window plus $10$~s of slack) is processed, so the z-score and low-pass filter span that window rather than the whole run. AABC's $500$-frame window spans all of the first rest run and the start of the second, and is processed as one series in both spaces. Splits, labels, and clip and window definitions follow Brainmarks \cite{lane2025cortexmae}. State decoding uses attention pooling over patch tokens; the other five targets mean-pool each scan and fit logistic regression. We report accuracy for the state-decoding targets
and balanced accuracy for the remaining targets, as the mean and standard deviation across
pretraining runs; contrasts compare the means. These standard deviations measure sensitivity to pretraining randomness, not uncertainty over new participants or populations \cite{varoquaux2018crossvalidation}.

\paragraph{Published models.}
Our rows in Table~\ref{tab:arc} use the same Brainmarks splits, labels, clips, and probes as rows 5--7 but read the stores described above rather than the official Brainmarks inputs \cite{lane2025cortexmae}. CortexMAE-V pretrains on $2{,}058$~h of HCP-YA in MNI space \cite{lane2025cortexmae}. NeuroSTORM standardizes all data to MNI space \cite{wang2025neurostorm}; its Hours entry is as reported in its preprint (arXiv:2506.11167v1). Omni-fMRI reports $49{,}497$ pretraining sessions but neither a template nor an hour total \cite{wang2026omnifmri}.

\subsection{Corpus size and evaluation sensitivity}\label{sec:downstream-sensitivity}

\begin{figure}[!ht]
  \centering
  \includegraphics{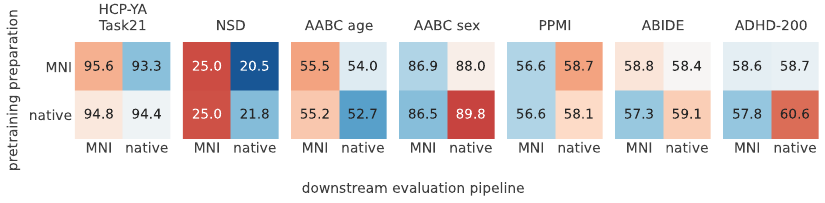}
  \caption{\textbf{Downstream preparation changes scores, with direction and magnitude varying
    by target.} Run-mean score of the two HCP-YA pretraining conditions (rows) evaluated through
    each downstream pipeline (columns). Color is the cell minus that target's four-cell mean on a
    shared $\pm3$-percentage-point scale. The comparison is descriptive because each preparation changes more
    than coordinate space.}\label{fig:space-grid}
\end{figure}

Figure~\ref{fig:space-grid} evaluates the same HCP-YA-pretrained models on both template-normalized and native-space scans. On Task21, the native-pretrained model changes from scoring lower on template-normalized scans to scoring higher on native-space scans. On NSD, both models perform better on template-normalized scans. Thus, the effect of evaluation preparation depends on both the pretrained model and the classification task.

\begin{figure}[H]
  \centering
  \includegraphics{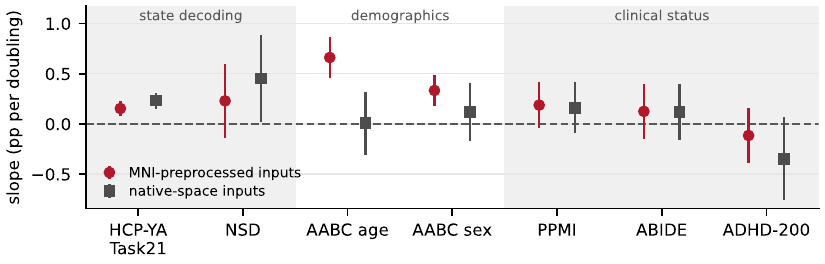}
  \caption{\textbf{Scaling slopes depend on the target and downstream evaluation pipeline.}
    OLS slopes in percentage points gained per doubling of corpus BOLD hours, across six
    OpenNeuro subsets; bars are nominal, unadjusted $95\%$
    $t$ intervals fitted across individual pretraining runs.}
  \label{fig:scaling-effects}
\end{figure}

Table~\ref{tab:scaling-subsets} gives the dimensions of the cumulative OpenNeuro subsets.
Figure~\ref{fig:scaling-effects} shows fitted slopes for both evaluation pipelines. Age gains $0.66$ percentage points per doubling of pretraining hours with template-normalized evaluation but only $0.01$ with native-space evaluation. More pretraining data therefore does not consistently improve age classification across preprocessing choices. Task21 improves under both preparations, while the clinical tasks show mixed trends.

\begin{table}[H]
\centering
\footnotesize
\setlength{\tabcolsep}{6pt}
\begin{tabular}{@{}r r r r r@{}}
\toprule
BOLD h & Within-study IDs & Studies & BOLD runs & Task names \\
\midrule
747 & 972 & 459 & 5,745 & 782 \\
1,520 & 2,002 & 604 & 11,644 & 947 \\
2,984 & 3,890 & 708 & 22,894 & 1,103 \\
5,919 & 7,801 & 762 & 45,600 & 1,206 \\
11,837 & 15,578 & 800 & 91,139 & 1,258 \\
22,373 & 29,678 & 837 & 172,614 & 1,312 \\
\bottomrule
\end{tabular}
\vspace{0.5em}
\caption{\textbf{Corpus dimensions increase together.} Duration is rounded to the nearest hour; task names are as each study supplied them. The two largest subsets contain 14 and 62 subjects stored twice (Appendix~\ref{sec:corpus-details}).}
\label{tab:scaling-subsets}
\end{table}

\begin{figure}[H]
  \centering
  \includegraphics[width=\textwidth,height=0.76\textheight,keepaspectratio]{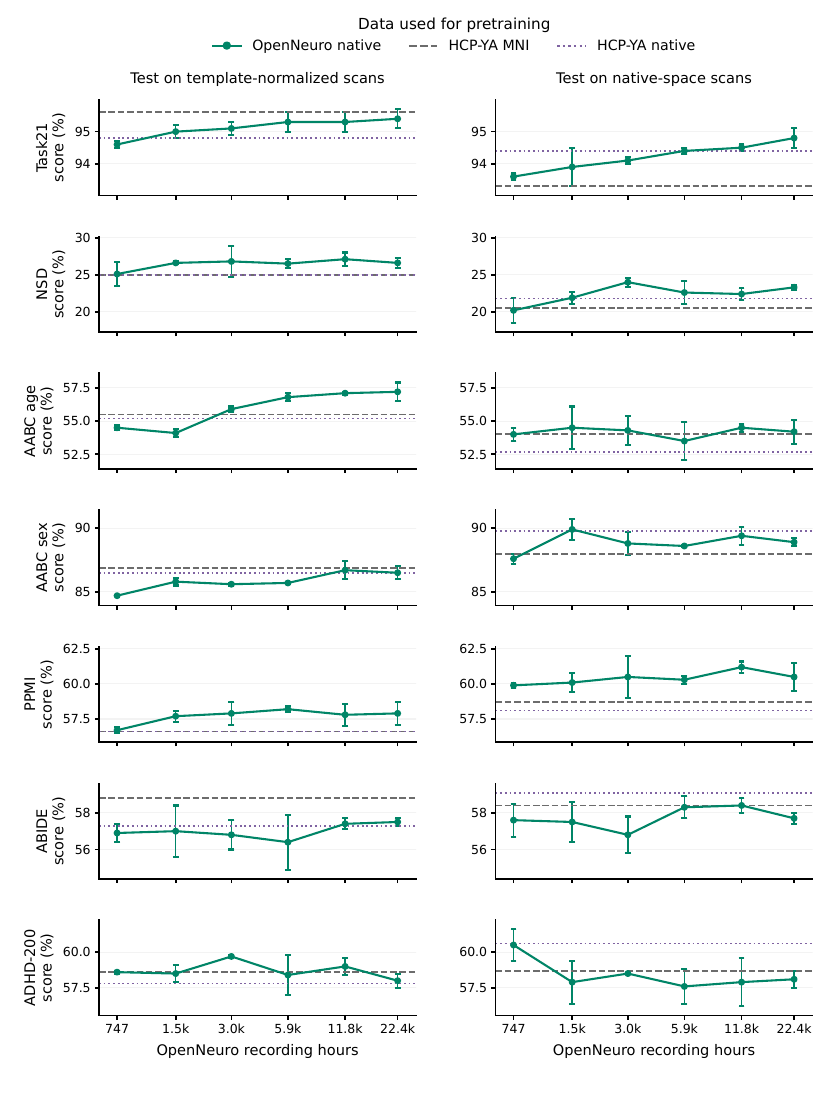}
  \caption{\textbf{How more OpenNeuro pretraining data affects each task under two evaluation preparations.} Points and bars show mean $\pm$ s.d.\ across pretraining runs (Table~\ref{tab:benchmark-full}). Columns distinguish whether evaluation scans were normalized to a template or kept in native space. Each task uses the same vertical scale across columns. Dashed and dotted lines show HCP-YA MNI- and native-pretrained reference means. S.d.\ values reported as $<0.05$ are drawn at $0.05$. All OpenNeuro models train for $200{,}000$ updates.}
  \label{fig:corpus-scaling-grid}
\end{figure}

Table~\ref{tab:benchmark-full} reports scores under both downstream evaluation pipelines, and Figure~\ref{fig:corpus-scaling-grid} plots the full scaling curves.
Coordinate frame, correction history, and mask extent change together across them, so the
comparison is between complete pipelines rather than between coordinate spaces.

\begin{table}[H]
\centering
\footnotesize
\setlength{\tabcolsep}{2pt}
\renewcommand{\arraystretch}{1.06}
\begin{tabular}{@{}l r r cc cc ccc@{}}
\toprule
& & & \multicolumn{2}{c}{State decoding} & \multicolumn{2}{c}{\shortstack{Demographics\\(AABC)}} & \multicolumn{3}{c}{Clinical status} \\
\cmidrule(lr){4-5}\cmidrule(lr){6-7}\cmidrule(lr){8-10}
Model & BOLD h & Seeds & Task21 & NSD & Age & Sex & PPMI & ABIDE & ADHD-200 \\
\midrule
\multicolumn{10}{@{}l}{\emph{MNI-preprocessed benchmark inputs}} \\
\rowcolor{black!7} OpenNeuro (native) & 22,373 & 3 & 95.4{\scriptsize$\pm$0.3} & 26.6{\scriptsize$\pm$0.7} & 57.2{\scriptsize$\pm$0.7} & 86.5{\scriptsize$\pm$0.5} & 57.9{\scriptsize$\pm$0.8} & 57.5{\scriptsize$\pm$0.2} & 58.0{\scriptsize$\pm$0.5} \\
\rowcolor{black!7} OpenNeuro (native) & 11,837 & 2 & 95.3{\scriptsize$\pm$0.3} & 27.1{\scriptsize$\pm$0.9} & 57.1{\scriptsize$\pm$0.1} & 86.7{\scriptsize$\pm$0.7} & 57.8{\scriptsize$\pm$0.8} & 57.4{\scriptsize$\pm$0.3} & 59.0{\scriptsize$\pm$0.6} \\
\rowcolor{black!7} OpenNeuro (native) & 5,919 & 2 & 95.3{\scriptsize$\pm$0.3} & 26.5{\scriptsize$\pm$0.6} & 56.8{\scriptsize$\pm$0.3} & 85.7{\scriptsize$\pm$0.1} & 58.2{\scriptsize$\pm$0.2} & 56.4{\scriptsize$\pm$1.5} & 58.4{\scriptsize$\pm$1.4} \\
\rowcolor{black!7} OpenNeuro (native) & 2,984 & 2 & 95.1{\scriptsize$\pm$0.2} & 26.8{\scriptsize$\pm$2.1} & 55.9{\scriptsize$\pm$0.2} & 85.6{\scriptsize$\pm$0.1} & 57.9{\scriptsize$\pm$0.8} & 56.8{\scriptsize$\pm$0.8} & 59.7{\scriptsize$\pm$0.1} \\
\rowcolor{black!7} OpenNeuro (native) & 1,520 & 2 & 95.0{\scriptsize$\pm$0.2} & 26.6{\scriptsize$\pm$0.2} & 54.1{\scriptsize$\pm$0.3} & 85.8{\scriptsize$\pm$0.3} & 57.7{\scriptsize$\pm$0.4} & 57.0{\scriptsize$\pm$1.4} & 58.5{\scriptsize$\pm$0.6} \\
\rowcolor{black!7} OpenNeuro (native) & 747 & 2 & 94.6{\scriptsize$\pm$0.1} & 25.1{\scriptsize$\pm$1.6} & 54.5{\scriptsize$\pm$0.2} & 84.7{\scriptsize$\pm$<0.05} & 56.7{\scriptsize$\pm$0.2} & 56.9{\scriptsize$\pm$0.5} & 58.6{\scriptsize$\pm$0.1} \\
\rowcolor{black!7} HCP-YA (MNI) & 1,482 & 3 & 95.6{\scriptsize$\pm$0.2} & 25.0{\scriptsize$\pm$1.0} & 55.5{\scriptsize$\pm$0.3} & 86.9{\scriptsize$\pm$0.2} & 56.6{\scriptsize$\pm$1.2} & 58.8{\scriptsize$\pm$1.6} & 58.6{\scriptsize$\pm$0.6} \\
\rowcolor{black!7} HCP-YA (native) & 1,482 & 3 & 94.8{\scriptsize$\pm$0.3} & 25.0{\scriptsize$\pm$1.0} & 55.2{\scriptsize$\pm$0.3} & 86.5{\scriptsize$\pm$0.9} & 56.6{\scriptsize$\pm$1.2} & 57.3{\scriptsize$\pm$1.7} & 57.8{\scriptsize$\pm$0.6} \\
\midrule
\multicolumn{10}{@{}l}{\emph{Native-space benchmark inputs}} \\
\rowcolor{black!7} OpenNeuro (native) & 22,373 & 3 & 94.8{\scriptsize$\pm$0.3} & 23.3{\scriptsize$\pm$0.3} & 54.2{\scriptsize$\pm$0.9} & 88.9{\scriptsize$\pm$0.3} & 60.5{\scriptsize$\pm$1.0} & 57.7{\scriptsize$\pm$0.3} & 58.1{\scriptsize$\pm$0.6} \\
\rowcolor{black!7} OpenNeuro (native) & 11,837 & 2 & 94.5{\scriptsize$\pm$0.1} & 22.4{\scriptsize$\pm$0.8} & 54.5{\scriptsize$\pm$0.3} & 89.4{\scriptsize$\pm$0.7} & 61.2{\scriptsize$\pm$0.4} & 58.4{\scriptsize$\pm$0.4} & 57.9{\scriptsize$\pm$1.7} \\
\rowcolor{black!7} OpenNeuro (native) & 5,919 & 2 & 94.4{\scriptsize$\pm$0.1} & 22.6{\scriptsize$\pm$1.6} & 53.5{\scriptsize$\pm$1.4} & 88.6{\scriptsize$\pm$0.1} & 60.3{\scriptsize$\pm$0.3} & 58.3{\scriptsize$\pm$0.6} & 57.6{\scriptsize$\pm$1.2} \\
\rowcolor{black!7} OpenNeuro (native) & 2,984 & 2 & 94.1{\scriptsize$\pm$0.1} & 24.0{\scriptsize$\pm$0.6} & 54.3{\scriptsize$\pm$1.1} & 88.8{\scriptsize$\pm$0.9} & 60.5{\scriptsize$\pm$1.5} & 56.8{\scriptsize$\pm$1.0} & 58.5{\scriptsize$\pm$<0.05} \\
\rowcolor{black!7} OpenNeuro (native) & 1,520 & 2 & 93.9{\scriptsize$\pm$0.6} & 21.9{\scriptsize$\pm$0.8} & 54.5{\scriptsize$\pm$1.6} & 89.9{\scriptsize$\pm$0.8} & 60.1{\scriptsize$\pm$0.7} & 57.5{\scriptsize$\pm$1.1} & 57.9{\scriptsize$\pm$1.5} \\
\rowcolor{black!7} OpenNeuro (native) & 747 & 2 & 93.6{\scriptsize$\pm$0.1} & 20.2{\scriptsize$\pm$1.7} & 54.0{\scriptsize$\pm$0.5} & 87.6{\scriptsize$\pm$0.4} & 59.9{\scriptsize$\pm$0.2} & 57.6{\scriptsize$\pm$0.9} & 60.5{\scriptsize$\pm$1.1} \\
\rowcolor{black!7} HCP-YA (MNI) & 1,482 & 3 & 93.3{\scriptsize$\pm$0.2} & 20.5{\scriptsize$\pm$1.2} & 54.0{\scriptsize$\pm$0.5} & 88.0{\scriptsize$\pm$0.4} & 58.7{\scriptsize$\pm$0.5} & 58.4{\scriptsize$\pm$0.5} & 58.7{\scriptsize$\pm$0.6} \\
\rowcolor{black!7} HCP-YA (native) & 1,482 & 3 & 94.4{\scriptsize$\pm$0.3} & 21.8{\scriptsize$\pm$0.6} & 52.7{\scriptsize$\pm$1.0} & 89.8{\scriptsize$\pm$0.3} & 58.1{\scriptsize$\pm$0.9} & 59.1{\scriptsize$\pm$0.8} & 60.6{\scriptsize$\pm$1.3} \\
\bottomrule
\end{tabular}
\vspace{0.5em}
\caption{\textbf{Benchmark scores under both downstream evaluation pipelines.} Block headings identify benchmark-input preparation. In the Model column, `native' denotes the native-space pretraining condition and `MNI' the official MNI-preprocessed HCP-YA data. Rows are six OpenNeuro subsets and two HCP-YA models; values are accuracy (\%) for Task21 and NSD and balanced accuracy otherwise, reported as mean $\pm$ s.d.\ over pretraining runs. BOLD h is duration rounded to the nearest hour.}
\label{tab:benchmark-full}
\end{table}

\clearpage
\clearpage
\subsection{Patch feature importance analysis}

\begin{figure}[H]
    \centering
    \begin{subfigure}{0.48\textwidth}
        \centering
        \includegraphics[width=\linewidth]{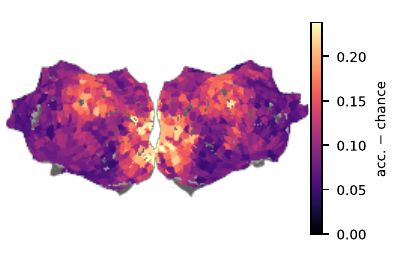}
        \caption{Task decoding above chance, full-OpenNeuro model.}
        \label{fig:patch_decoding}
    \end{subfigure}\hfill
    \begin{subfigure}{0.48\textwidth}
        \centering
        \includegraphics[width=\linewidth]{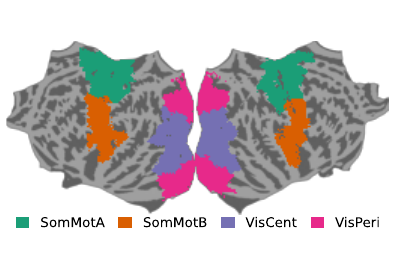}
        \caption{Brain region schematic for somatomotor and visual networks.}
        \label{fig:patch_network}
    \end{subfigure}
    \caption{\textbf{Task information concentrates in visual and somatomotor patches.}
    (a) One logistic probe per patch, fitted on that patch's temporally averaged final-layer feature and scored
    leave-one-subject-out on HCP-YA Task21; color is balanced accuracy above the $1/21$
    chance rate, and patches that do not clear a permutation threshold are left unpainted.
    (b) The same surface under the $17$-network Schaefer parcellation, showing its two
    somatomotor and two visual networks.}
    \label{fig:patch-importance}
\end{figure}

Which parts of cortex carry task information that a single patch can express on its own? We
rerun the HCP-YA Task21 benchmark on $20$ subjects and fit one regularized logistic probe per
patch, using only that patch's temporally averaged feature at the last encoder block and holding out one subject at a
time. Figure~\ref{fig:patch_decoding} paints each patch's balanced accuracy above chance on the
cortical surface. Peak accuracy concentrates in the central visual and somatomotor A networks of
the $17$-network Schaefer parcellation \cite{schaefer2018local}
(Figure~\ref{fig:patch_network}), which labels the network estimate of Yeo et al.~\cite{yeo2011organization}. Because the encoder attends over the whole
brain, a bright patch marks where the model writes task identity, not exclusively where
it read the information from.

\clearpage
\subsection{What the representations encode}\label{sec:representations}

\begin{figure}[H]
  \centering
  \begin{subfigure}[t]{0.32\textwidth}
    \includegraphics[width=\linewidth]{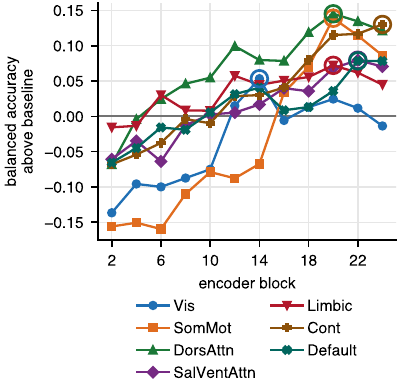}
    \caption{OpenNeuro-pretrained model, by network.}\label{fig:roi-networks}
  \end{subfigure}\hfill
  \begin{subfigure}[t]{0.32\textwidth}
    \includegraphics[width=\linewidth]{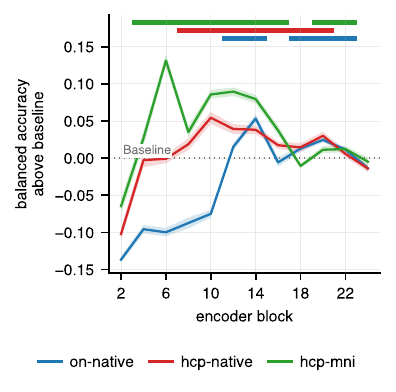}
    \caption{Visual network across pretraining conditions.}\label{fig:roi-compare}
  \end{subfigure}\hfill
  \begin{subfigure}[t]{0.32\textwidth}
    \includegraphics[width=\linewidth]{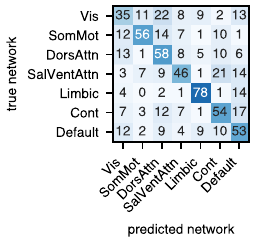}
    \caption{Network confusion at the final block (\%).}\label{fig:roi-confusion}
  \end{subfigure}
  \caption{\textbf{Network information depends on both network and encoder depth.}
  (a,b) Network-probe balanced accuracy minus a position-only baseline (zero means no gain over patch coordinates). In (a), circles mark each network's peak block. In (b), shading gives subject-bootstrap $95\%$ intervals, and bars mark blocks above baseline (one-sided paired permutation test over subjects, corrected for multiple comparisons).
  (c) Row-normalized confusion at the final block of the OpenNeuro-pretrained model.
  Abbreviations identify Yeo networks; on-native, hcp-native, and hcp-mni denote the OpenNeuro
  native, HCP-YA native, and HCP-YA MNI pretraining conditions, respectively.}
  \label{fig:roi}
\end{figure}

These exploratory analyses probe selected checkpoints on held-out HCP-YA scans: Figure~\ref{fig:layer-probes} uses native-space inputs and Figure~\ref{fig:roi} MNI-preprocessed resting-state inputs.
They address complementary questions: whether features support state or trait decoding at
different depths and whether individual tokens predict network membership beyond their location. They are not direct tests of learned anatomical
alignment in native space.

\subsubsection{Task decoding improves in deeper layers; age and sex plateau earlier}\label{sec:layer-probes}

\begin{figure}[H]
  \centering
  \includegraphics[width=0.58\textwidth]{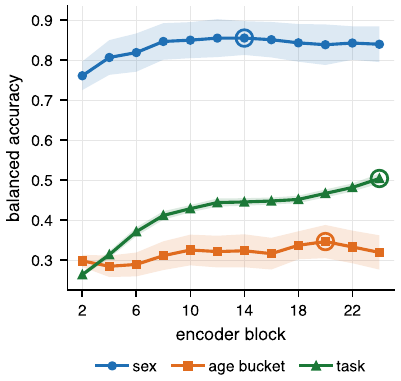}
  \caption{\textbf{Task information becomes more accessible at deeper layers.}
  Probes use mean-pooled features from every other encoder block of the full-OpenNeuro model (one seed) on native-space HCP-YA validation data ($100$ subjects).
  Task decoding improves with depth, while age-bucket and sex decoding change comparatively
  little. These exploratory probes differ from the attentive state-decoding heads used in the
  main benchmark, so their absolute scores should not be compared with Table~\ref{tab:arc}. Shading is $\pm1$ s.e.\ across cross-validation folds; circles mark each target's peak block.}
  \label{fig:layer-probes}
\end{figure}

Task condition becomes easier to predict from deeper layers, while age and sex are already predictable from early layers (Figure~\ref{fig:layer-probes}), consistent with contributions from anatomy or acquisition as well as BOLD dynamics.
This suggests choosing the feature layer separately for each task, but does not identify which
signals support age and sex prediction. Temporal-shuffling, geometry-only, and structural-image controls would
be needed to separate these explanations.

\clearpage
\subsubsection{Network identity is partly predictable beyond patch position}\label{sec:network-probes}

We assign each patch its majority-voxel label in the Yeo seven-network atlas
\cite{yeo2011organization} and fit logistic probes to individual patch features.
One-versus-rest balanced accuracy is pooled over out-of-fold predictions, with intervals from a
bootstrap over $25$ participants. A one-nearest-neighbor readout from patch coordinates uses the
same folds and provides a position-only control. This matters because network membership is
already strongly predictable from anatomical location.

For the OpenNeuro-pretrained model, final-layer features exceed that control by $13.0$ percentage
points for Cont and $12.1$ for DorsAttn. Visual-network decoding instead
peaks at block $14$ ($69.5\%$ vs.\ a $64.2\%$ positional baseline) and falls to $62.8\%$ at block
$24$. The HCP-YA MNI- and native-pretrained models reach their visual-network peaks earlier, at
blocks $6$ and $10$, but also end near or below the positional baseline.
A deeper layer can therefore be less informative about a patch's own network. Attention lets
patches exchange information across the brain, which could make a feature more useful for
predicting the current task while making its original location harder to identify.

\subsection{Dataset acknowledgments}\label{sec:data-ack}
Data were provided in part by the Human Connectome Project, WU-Minn Consortium (Principal Investigators: David Van Essen and Kamil Ugurbil; 1U54MH091657) funded by the 16 NIH Institutes and Centers that support the NIH Blueprint for Neuroscience Research; and by the McDonnell Center for Systems Neuroscience at Washington University.

Data, methods used, and/or research reported in this publication were provided in whole or in part by the Aging Adult Brain Connectome (AABC) project (U19AG073585) and the Human Connectome Project in Aging (HCP-A, U01AG052564) funded by the National Institute on Aging of the National Institutes of Health. HCP-A was further supported by funds provided by the McDonnell Center for Neuroscience at Washington University in St.~Louis. Investigators within AABC and HCP-A contributed to the design and implementation of the study and/or provided data but may not have directly contributed to the analysis or writing of this publication. A complete listing of investigators in the AABC Consortium can be found at: \url{https://agingadultbrainconnectome.wustl.edu/research/}. The content of this publication is solely the responsibility of the author(s) and does not necessarily represent the official views of the National Institutes of Health and/or AABC Consortium members.

Data used in the preparation of this article was obtained on \mbox{2025-11-07} from the Parkinson's Progression Markers Initiative (PPMI) database (\href{https://www.ppmi-info.org/access-data-specimens/download-data}{\nolinkurl{www.ppmi-info.org/access-data-specimens/download-data}}), RRID:SCR\_006431. For up-to-date information on the study, visit \href{https://www.ppmi-info.org}{\nolinkurl{www.ppmi-info.org}}.
PPMI -- a public-private partnership -- is funded by the Michael J. Fox Foundation for Parkinson's Research and funding partners, including AbbVie, Alamar Biosciences, Aligning Science Across Parkinson's (ASAP), Arrowhead Pharma, Arvinas, AskBio, BIAL, BioArctic, Biohaven, BlueRock Therapeutics, Bristol Myers Squibb, Calico Labs, Capsida Biotherapeutics, Critical Path Institute, DaCapo Brainscience, Denali, Edmond J. Safra Foundation, Eli Lilly, Gain Therapeutics, GE Healthcare, Genentech, GSK, Insitro, Johnson \& Johnson Innovative Medicine, Lundbeck, Merck, Neumora, Neuron23, Novartis, Olink, Regeneron, Roche, Sanofi, Tenvie, UCB, Vanqua Bio, Voyager Therapeutics, The Weston Family Foundation.

Collection of the NSD dataset was supported by NSF IIS-1822683 and NSF IIS-1822929.

For ABIDE~I, primary support for the work by Adriana Di Martino was provided by the NIMH (K23MH087770) and the Leon Levy Foundation, and primary support for the work by Michael P. Milham and the INDI team was provided by gifts from Joseph P. Healy and the Stavros Niarchos Foundation to the Child Mind Institute, as well as by an NIMH award to MPM (R03MH096321).

The ADHD-200 sites we used were funded by NIMH (R01MH083246), Autism Speaks, the Stavros Niarchos Foundation, the Leon Levy Foundation and an endowment from Phyllis Green and Randolph C\={o}wen (NYU Child Study Center); China's Ministry of Health (200802073), Ministry of Science and Technology (2007BAI17B03) and National Natural Science Foundation (30970802, 81020108022, 8100059) and the Open Research Fund of the State Key Laboratory of Cognitive Neuroscience and Learning (Peking University); Autism Speaks and NIH (R01NS048527, R01MH078160, R01MH085328, M01RR00052, P41RR15241, HD-24061) (Kennedy Krieger Institute); and NWO Groot (NeuroIMAGE).

We thank the researchers who shared their data on OpenNeuro; our released manifest lists the accessions we used.

\end{document}